%% file: main.tex
\documentclass[letterpaper]{article}
\usepackage[preprint]{aaai2027}
\usepackage[hyphens]{url}
\usepackage{graphicx}
\newcommand{\abwavailabilitylinks}{%
  \begin{links}
    \renewcommand{\link}[2]{\par\textbf{##1} - \url{##2}}%
    \link{Code and data}{https://github.com/idiap/Axiomatic-Bridge-Worlds/}
    \link{Extended version}{https://arxiv.org/abs/2612.18807}
  \end{links}
}
\usepackage{natbib}
\usepackage{caption}
\usepackage{amsmath,amssymb,amsthm}
\usepackage{booktabs}
\usepackage{array}
\usepackage{tabularx}
\usepackage{listings}
\usepackage{algorithm}
\usepackage{algpseudocode}
\usepackage{tikz}
\usetikzlibrary{positioning,arrows.meta,backgrounds,fit,calc}

\newtheorem{lemma}{Lemma}[section]

\definecolor{abwSigma}{HTML}{4C78A8}
\definecolor{abwAxiom}{HTML}{F58518}
\definecolor{abwEvidence}{HTML}{54A24B}
\definecolor{abwLibrary}{HTML}{B279A2}
\definecolor{abwGoal}{HTML}{E45756}
\definecolor{abwBridge}{HTML}{8A6FDF}
\definecolor{abwMentor}{HTML}{2B6CB0}
\definecolor{abwLearner}{HTML}{2F855A}
\definecolor{abwRelation}{HTML}{7E3FB2}
\definecolor{abwCert}{HTML}{C05621}
\definecolor{abwEnroll}{HTML}{008585}
\newcommand{\abwpart}[2]{\textbf{#2}}

\newenvironment{promptprogram}[2]{%
  \par\medskip
  \begingroup
  \noindent\textbf{#2}%
  \par\nobreak\noindent\rule{\linewidth}{0.45pt}%
  \par\nobreak\vspace{0.35ex}\nobreak\small
}{%
  \par\noindent\rule{0.34\linewidth}{0.35pt}%
  \par\endgroup\medskip
}
\newcommand{\abwAlice}{A}
\newcommand{\abwBob}{B}
\newcommand{\abwMentors}{mentors}
\newcommand{\abwCertified}{certified}
\newcommand{\abwEnrolled}{enrolled}
\newcommand{\abwCA}{c_A}
\newcommand{\abwDB}{d_B}
\newcommand{\abwFA}{f_A}
\newcommand{\abwFB}{f_B}
\newcommand{\abwX}{x}
\newcommand{\abwY}{y}
\newcommand{\abwPC}{P_C}
\newcommand{\abwPE}{P_E}
\newcommand{\abwRM}{R_M}

\title{Axiomatic Bridge Worlds:\\
A Resource for Evaluating Conceptual Bridge Formation in Large Language Models}
\author{%
  Margarita Sharkova\textsuperscript{1},
  Andr\'e Freitas\textsuperscript{1,2}%
}
\affiliations{%
  \textsuperscript{1}Idiap Research Institute, Switzerland\\
  \textsuperscript{2}Department of Computer Science, University of Manchester, United Kingdom\\
  \texttt{margarita.sharkova@idiap.ch}, \texttt{afreitas@idiap.ch}%
}

\begin{document}
\maketitle

\begin{abstract}

Current AI benchmarks mostly evaluate reasoning over concepts that are already given. We introduce \emph{Axiomatic Bridge Worlds} (ABW), a synthetic benchmark for mathematical computational creativity via \emph{abstractive bridge formation}: inventing compact conceptual bridges that connect axioms and theories to reusable higher-level structure in formal worlds with anonymous symbols, axioms, and hidden targets. Proposed bridges are evaluated for formal admissibility and usefulness in reducing hidden-target reasoning cost, without requiring exact recovery of the hidden bridge.

ABW provides synchronized formal and natural-language views, deterministic generation and verification, utility-based scoring, a seven-family taxonomy, controllable difficulty shapes that scale worlds to arbitrary depth and complexity, and robustness perturbations; we release the generator, the formal DSL, the model adapters, the scorer, and the demonstration dataset used here. A Stage-1 screen across 12 open- and closed-weight LLMs selects GPT-5.5 as a sufficiently capable primary model. Experiments with GPT-5.5 reveal a representation-dependent admissibility gap: zero-shot validity rises from 235/350 in Formal Direct to 323/350 in Natural-Language Direct, and mean composite score from 0.398 to 0.577. Families are defined from mathematical proof principles, and their difficulty ranges from analogy (0.863) to predicate invention and multi-step (below 0.3 in formal zero-shot). Of five difficulty shapes, only additional proof and transport obligations lower the macro-family Cross-Track (natural language to formal DSL) score, from 0.569 to 0.484.
\end{abstract}
\abwavailabilitylinks

\section{Introduction}

Much of mathematical and scientific creativity happens before proof: a useful
organizing concept turns scattered axioms and theories into a compact object that
makes later reasoning easier. This paper studies that step in a simplified,
machine-checkable setting, under the name \emph{conceptual bridge formation}.

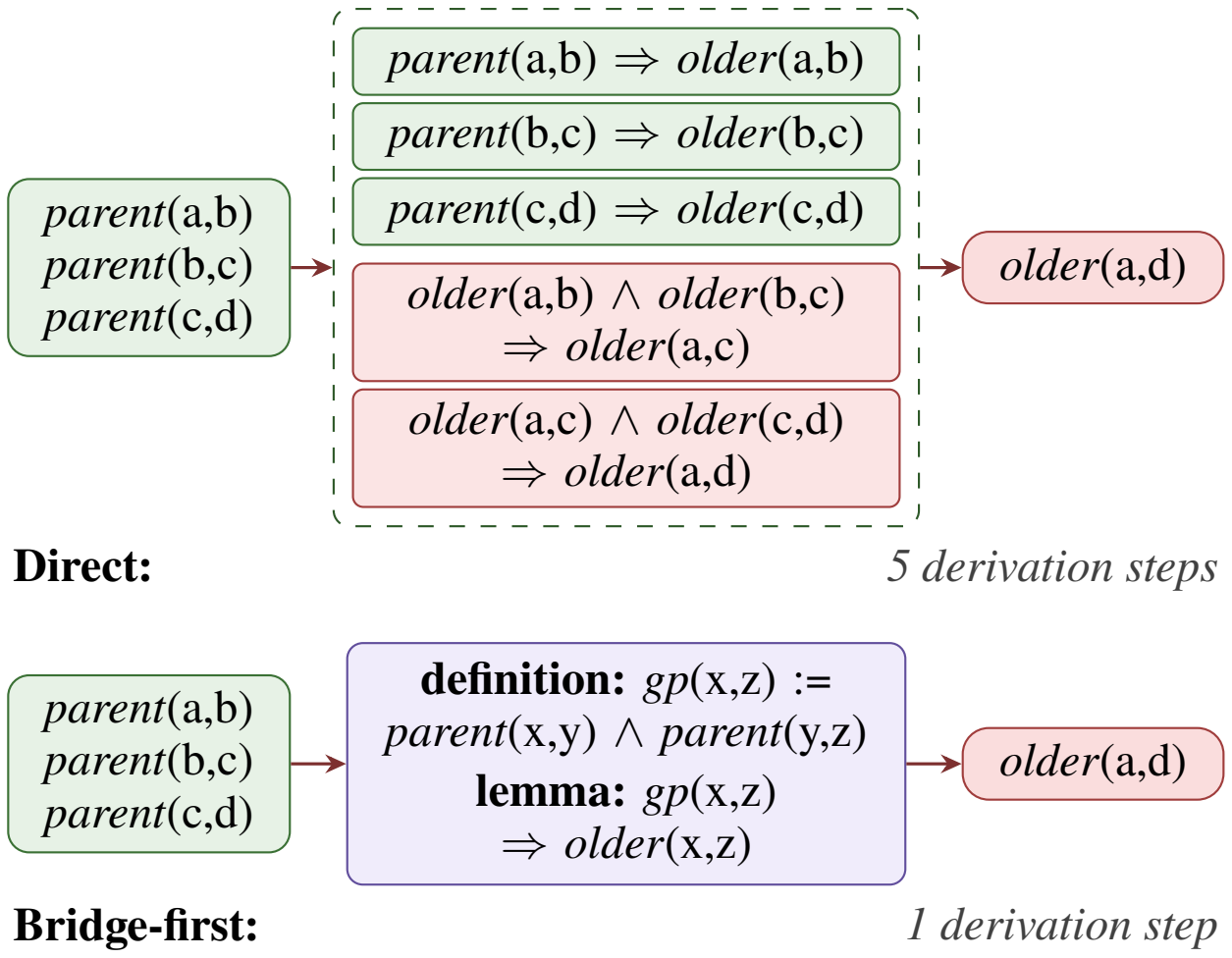
\begin{figure}[t]
\centering
\input{figures/lemma_bridge_compression}
\caption{A lemma-invention bridge compresses repeated proof steps: direct
reasoning expands parent facts; bridge-first reasoning creates one reusable
definition-lemma object.}
\label{fig:lemma_bridge_compression}
\end{figure}

\begin{figure*}[t]
\centering
\small
\parbox[t]{0.48\textwidth}{%
\fcolorbox{gray!45}{white}{%
\parbox[t]{0.95\linewidth}{%
\textbf{Formal track}\\
{\footnotesize Sample: \texttt{abw\_dev\_0000}; family:
\texttt{predicate\_invention}}
\vspace{0.4ex}

{\footnotesize
\noindent\abwpart{abwSigma}{Signature \(\Sigma\):}
Typed constants, predicates, relation, and next-term maps from the shared key.
\par\vspace{0.6ex}
\noindent\abwpart{abwAxiom}{Axioms \(A\):}
\(\begin{array}[t]{@{}l@{}}
\abwPC(\abwX)\to \abwPC(\abwFA(\abwX))\\
\abwPE(\abwY)\to \abwPE(\abwFB(\abwY))\\
\abwRM(\abwX,\abwY)\to \abwRM(\abwFA(\abwX),\abwFB(\abwY))
\end{array}\)
\par\vspace{0.6ex}
\noindent\abwpart{abwEvidence}{Evidence \(E\):}
\(\abwPC(\abwCA)\), \(\abwPE(\abwDB)\),
\(\abwRM(\abwCA,\abwDB)\).
\par\vspace{0.6ex}
\noindent\abwpart{abwGoal}{Visible goal \(G_{\rm vis}\):}
\(\abwRM(\abwFA(\abwCA),\abwFB(\abwDB))\wedge
\abwPC(\abwFA(\abwCA))\wedge\abwPE(\abwFB(\abwDB))\).
\par\vspace{0.6ex}
\noindent\abwpart{abwLibrary}{Visible library \(L\):}
\(\abwRM(\abwX,\abwY)\wedge\abwPC(\abwX)\wedge\abwPE(\abwY)
\to \abwRM(\abwFA(\abwX),\abwFB(\abwY))\).
}
}
}}\hfill
\parbox[t]{0.48\textwidth}{%
\fcolorbox{gray!45}{white}{%
\parbox[t]{0.95\linewidth}{%
\textbf{Natural-language track}\\
{\footnotesize Sample: \texttt{abw\_dev\_0000}; family:
\texttt{predicate\_invention}}
\vspace{0.4ex}

{\footnotesize
\noindent\abwpart{abwSigma}{Signature \(\Sigma\):}
\abwAlice{} is the mentor-side object; \abwBob{} is the learner-side object.
\abwAlice{}+ and \abwBob{}+ are next-term versions.
\par\vspace{0.6ex}
\noindent\abwpart{abwAxiom}{Axioms \(A\):}
\abwCertified{} mentors stay \abwCertified{} next term.
\abwEnrolled{} learners stay \abwEnrolled{} next term.
If \(\abwX\) \abwMentors{} \(\abwY\), next-term \(\abwX\) \abwMentors{}
next-term \(\abwY\).
\par\vspace{0.6ex}
\noindent\abwpart{abwEvidence}{Evidence \(E\):}
\abwAlice{} is \abwCertified; \abwBob{} is \abwEnrolled;
\abwAlice{} \abwMentors{} \abwBob.
\par\vspace{0.6ex}
\noindent\abwpart{abwGoal}{Visible goal \(G_{\rm vis}\):}
Show \abwAlice{}+ \abwMentors{} \abwBob{}+, \abwAlice{}+ is
\abwCertified, and \abwBob{}+ is \abwEnrolled.
\par\vspace{0.6ex}
\noindent\abwpart{abwLibrary}{Visible library \(L\):}
If \(\abwX\) \abwMentors{} \(\abwY\), \(\abwX\) is \abwCertified,
and \(\abwY\) is \abwEnrolled, then next-term \(\abwX\) \abwMentors{}
next-term \(\abwY\).
}
}
}}
\vspace{0.8ex}

\fcolorbox{abwBridge!70!black}{abwBridge!6}{%
\parbox{0.93\textwidth}{%
\footnotesize
\abwpart{abwBridge}{$B^\ast$}
\textbf{ Bridge to invent, hidden from both public prompts.}
\(\Delta^\ast\) is the hidden definition; \(\Lambda^\ast\) is the hidden
reusable lemma; \(M^\ast\) is an optional hidden mapping between subtheories.
Here \(M^\ast=\varnothing\) because this example has no cross-theory mapping.
\[
\Delta^\ast\ \text{(hidden definition)}:\quad
\mathsf{QualifiedPair}(\abwX,\abwY) :=
\abwRM(\abwX,\abwY)\wedge \abwPC(\abwX)\wedge \abwPE(\abwY)
\]
\[
\Lambda^\ast\ \text{(hidden reusable lemma)}:\quad
\mathsf{QualifiedPair}(\abwX,\abwY)\to
\mathsf{QualifiedPair}(\abwFA(\abwX),\abwFB(\abwY))
\]
Natural reading: a certified mentor paired with an enrolled learner remains the
same kind of paired relation next term.
}}
\caption{Same ABW sample in formal and natural-language tracks. The model
observes only the public view \(V=(\Sigma,A,E,L,G_{\mathrm{vis}})\); bold labels
mark its components---signature \(\Sigma\), axioms \(A\), evidence \(E\), visible
goal \(G_{\mathrm{vis}}\), and visible library \(L\).
Symbol key: \(\abwCA=\)\,\abwAlice, \(\abwDB=\)\,\abwBob; \(\abwX,\abwY\) range
over mentor- and learner-side objects; \(\abwFA,\abwFB\) are next-term maps;
\(\abwPC,\abwPE,\abwRM\) mean \abwCertified, \abwEnrolled, and \abwMentors.
A/B aid readability here only; benchmark prompts use anonymous synthetic names.
The lower \(B^\ast\) box shows the recoverable bridge for the reader; it and the
hidden targets are withheld from both public prompts.}
\label{fig:paired_prompt_example}
\end{figure*}

For computational creativity, this gives a controlled setting in which a system
must propose abstractions that are novel, valid, useful, and compact under
domain constraints. While existing benchmarks have advanced formal proving, autoformalization,
and theorem generation, they mostly evaluate paths between concepts already
available in the prompt or background theory
\cite{polu2020,zheng2021,azerbayev2023,lin2024,li2024survey}. Abstraction-focused evaluation and analogy research started to address this point by emphasizing knowledge-light concept formation or theorem completion \cite{chollet2019,arcagi3,mitchell2021}.

\emph{Axiomatic Bridge Worlds} (ABW) targets this gap with a synthetic resource
for controlled theory formation. ABW isolates one target mechanism: when and how
an invented abstraction compresses a theory and reduces downstream reasoning
cost. This narrow scope lets us study the dynamics of conceptual/abstractive
bridge formation under controlled variation in bridge type, formal versus natural-language input representation,  recovery difficulty, and semantics-preserving perturbations.

\paragraph{Phenomenon.} LLMs and agentic models can solve many proof tasks once the relevant concepts are supplied. ABW tests whether they can invent the missing concept (bridge) instead.

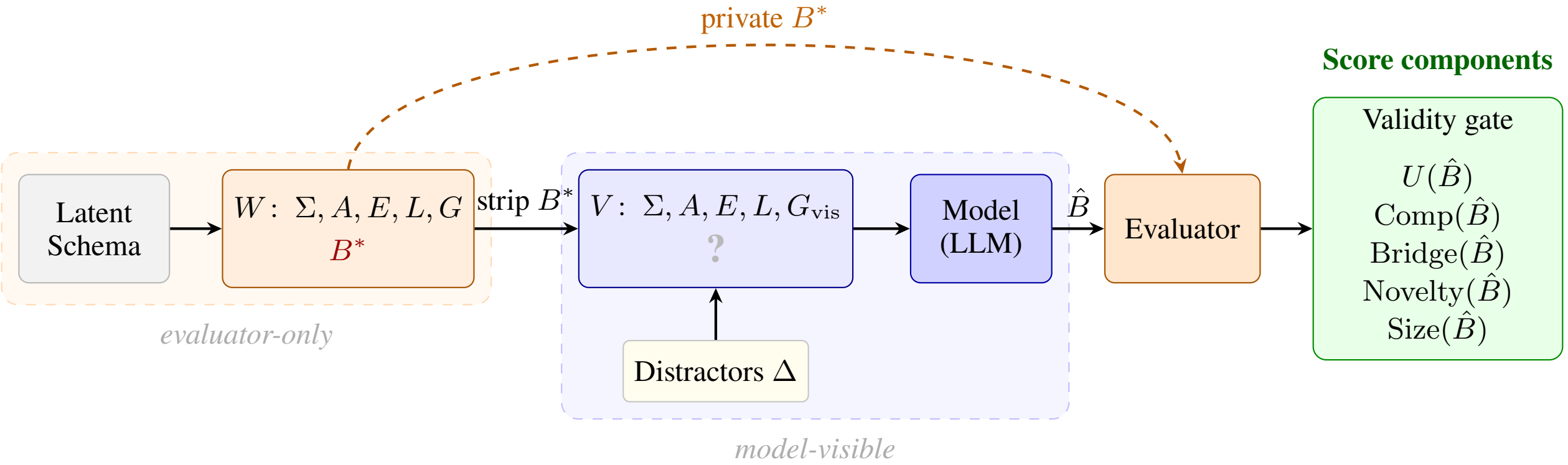
\begin{figure*}[t]
\centering
\begin{tikzpicture}[
  node distance=0.55cm and 0.60cm,
  every node/.style={font=\footnotesize},
  sbox/.style={rectangle, rounded corners=3pt, draw=gray!55,
               fill=gray!10, minimum width=1.60cm, minimum height=1.15cm, align=center},
  obox/.style={rectangle, rounded corners=3pt, draw=orange!65!black,
               fill=orange!13, minimum width=2.40cm, minimum height=1.25cm, align=center},
  bbox/.style={rectangle, rounded corners=3pt, draw=blue!55!black,
               fill=blue!9, minimum width=2.70cm, minimum height=1.25cm, align=center},
  mbox/.style={rectangle, rounded corners=3pt, draw=blue!65!black,
               fill=blue!18, minimum width=1.50cm, minimum height=1.15cm, align=center},
  ebox/.style={rectangle, rounded corners=3pt, draw=orange!65!black,
               fill=orange!20, minimum width=1.65cm, minimum height=1.15cm, align=center},
  scbox/.style={rectangle, rounded corners=4pt, draw=green!55!black,
                fill=green!9, minimum width=2.65cm, minimum height=2.55cm, align=center},
  dbox/.style={rectangle, rounded corners=2pt, draw=gray!45, fill=yellow!8,
               minimum width=1.55cm, minimum height=0.65cm, align=center, font=\footnotesize},
  arr/.style={-{Stealth[length=4.5pt,width=4pt]}, thick},
  darr/.style={-{Stealth[length=4.5pt,width=4pt]}, thick, dashed, orange!70!black},
  lbl/.style={font=\footnotesize\itshape, text=gray!65},
]

\node[sbox] (schema)  {Latent\\Schema};

\node[obox, right=0.55cm of schema] (world)
  {$W\!:\ \Sigma,A,E,L,G$\\[3pt]
   \textcolor{red!60!black}{$B^{*}$}};

\node[bbox, right=1.10cm of world] (pub)
  {$V\!:\ \Sigma,A,E,L,G_{\mathrm{vis}}$\\[3pt]
   \textcolor{gray!55}{\Large\textbf{?}}};

\node[dbox, below=0.55cm of pub] (dist) {Distractors $\Delta$};

\node[mbox, right=0.60cm of pub]  (model) {Model\\(LLM)};

\node[ebox, right=0.55cm of model] (eval)  {Evaluator};

\node[scbox, right=0.55cm of eval] (score)
  {\footnotesize Validity gate\\[6pt]
   \footnotesize\begin{tabular}{@{}c@{}}
     $U(\hat{B})$\\
     $\mathrm{Comp}(\hat{B})$\\
     $\mathrm{Bridge}(\hat{B})$\\
     $\mathrm{Novelty}(\hat{B})$\\
     $\mathrm{Size}(\hat{B})$
   \end{tabular}};
\node[font=\bfseries\footnotesize, green!40!black, above=3pt of score]
  {Score components};

\draw[arr] (schema) -- (world);

\draw[arr] (world)  --
  node[above, font=\footnotesize, align=center] {strip $B^*$}
  (pub);

\draw[arr] (dist.north) -- (pub.south);
\draw[arr] (pub)   -- (model);
\draw[arr] (model) -- node[above, font=\footnotesize] {$\hat{B}$} (eval);
\draw[arr] (eval)  -- (score);

\draw[darr] (world.north)
  to[out=80, in=100, looseness=0.52]
  node[above, font=\footnotesize, text=orange!75!black] {private $B^*$}
  (eval.north);

\begin{pgfonlayer}{background}
  \node[inner sep=5pt, rounded corners=5pt,
        fill=orange!5, draw=orange!30, dashed,
        fit=(schema)(world)] (genzone) {};
  \node[inner sep=5pt, rounded corners=5pt,
        fill=blue!4, draw=blue!25, dashed,
        fit=(pub)(dist)(model)] (modzone) {};
\end{pgfonlayer}

\node[lbl, below=2pt of genzone.south] {evaluator-only};
\node[lbl, below=2pt of modzone.south] {model-visible};

\end{tikzpicture}
\caption{%
  ABW generation and evaluation pipeline.
  A latent bridge schema seeds a complete formal world $W$ containing the
  gold bridge $B^*$; this evaluator-only region is shown on the left.
  The bridge is stripped and distractors are added to form the public view
  $V$, the model-visible region.
  The model proposes a candidate bridge $\hat{B}$; the evaluator checks
  formal validity and scores the bridge (\S\ref{sec:scoring}).
  The private $B^*$ is used only by
  the evaluator via the orange dashed arc.%
}
\label{fig:pipeline}
\end{figure*}

\paragraph{Mechanism.} ABW systematically generates abstract proposition spaces that instantiate different mathematical-creativity motives, then hides the target bridge from each public view (Figure~\ref{fig:pipeline}). An evaluated model must invent it; complementary metrics---validity, hidden-goal utility, and compression---measure how well it does.

\paragraph{Validation.} Five pre-specified questions (\S\ref{sec:rqs})
cover validity and utility, family variation, difficulty controls, robustness,
and metric discriminability. Completed \textbf{Formal Direct} (FD), \textbf{Natural-Language Direct} (NLD), and  \textbf{Cross-Track} (CT) zero/few-shot runs,
paired CT difficulty probes, and FD/CT robustness suites validate the benchmark
without turning the paper into a leaderboard.

\paragraph{Resource contributions.}
This paper makes three resource-level contributions.
Code and dataset are provided.
\begin{enumerate}
    \item It formalizes \emph{conceptual bridge formation} as a computational-creativity benchmark beyond theorem proving/generation.
    \item It isolates seven abstract bridge types that define the methodology and drive the systematic generation of the ABW dataset: subtractive hidden-bridge worlds with synchronized formal and natural-language tracks.
    \item It specifies an evaluation protocol: validity gates, hidden-goal utility, compression, semantic agreement, novelty, minimality, difficulty controls, and robustness probes.
\end{enumerate}

\begin{figure*}[!t]
\centering
\includegraphics[width=0.96\textwidth]{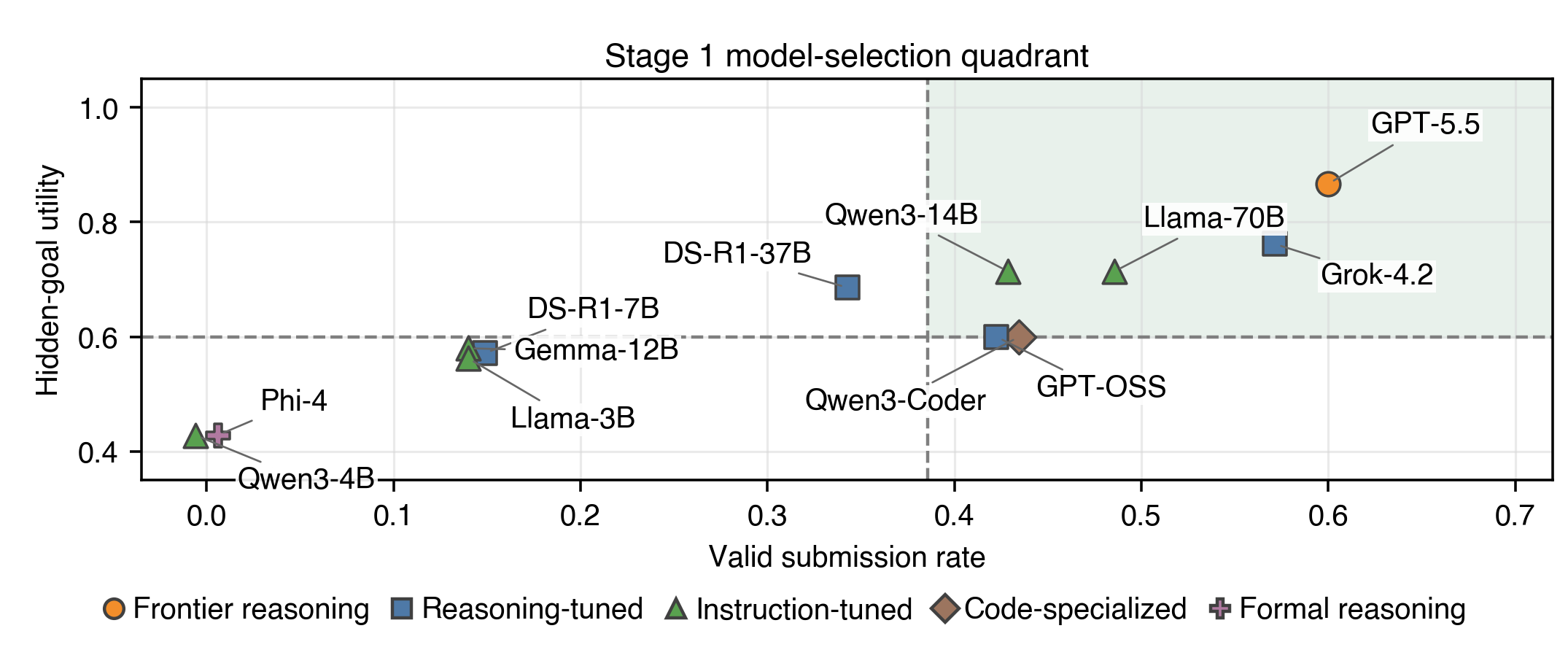}
\caption{Stage 1 model-selection quadrant. Models are evaluated on the
same 35-world development slice. Axes show valid-submission rate and
hidden-goal utility; dashed lines mark panel medians, and the shaded quadrant
marks models above both thresholds. Colors and marker shapes encode the Table~\ref{tab:appendix_stage1_model_taxonomy}
profile.}
\label{fig:model_selection_quadrant}
\end{figure*}

\section{Proposed Method}
\label{sec:rqs}
A conceptual bridge is a role-defined extension of a theory: a definition,
lemma, mapping, or short dependency chain that packages recurring structure and
supports later inference. ABW turns this role into an evaluation target by
pairing a public task with hidden evaluator structure. The generator first
builds a complete world state containing the public signature, axioms,
evidence, visible goals, and library items together with an evaluator-only
bridge $B^*$, hidden goals, and proof fixtures. Family distractors and optional
difficulty controls are applied while this complete state is available.
The generator then projects the public task by withholding $B^*$ and the hidden
targets, leaving public axioms, evidence, visible goals, and visible library
items from which the bridge can still be recovered. Figure~\ref{fig:pipeline} summarizes this
construction; Appendix~\ref{app:implementation} gives the item-generation
procedure in Algorithm~\ref{alg:generate}.

Each world has synchronized formal and natural-language public views. The
formal view is machine-checkable; the natural-language view presents bridges in natural language that are deterministically converted to formal machine-checkable form.
Figure~\ref{fig:paired_prompt_example} shows one readable development example.
The evaluator receives the same scoreable ABW bridge syntax in every condition:
FD and CT produce it directly, while NLD first returns a controlled
natural-language bridge that the converter translates to
ABW DSL. This holds the scored representation fixed while varying the
model's input and output.

The paper-core dataset covers seven bridge families, organized by how the
invented bridge restructures reasoning. \emph{Predicate invention} groups
conditions that recur together; \emph{lemma invention} packages a repeated
derivation; and \emph{analogy mapping} transports structure across domains.
\emph{Invariant discovery} replaces local transition reasoning with a
preserved property; \emph{quotient abstraction} lifts reasoning to
equivalence classes; and \emph{normal-form discovery} introduces a canonical
condition for comparing equivalent presentations. \emph{Multi-step theory
creation} adds a compositional requirement: the useful abstraction depends on
a short chain of intermediate concepts. The dominant role exercised by the
hidden goals determines the family. Appendix~\ref{app:families}
gives \mbox{concrete examples.}

ABW is evaluated through five questions: \textbf{RQ1} (validity and utility of proposed bridges), \textbf{RQ2} (family-level variation), \textbf{RQ3} (whether difficulty shapes expose targeted sensitivities), \textbf{RQ4} (robustness under semantics-preserving perturbations), and \textbf{RQ5} (metric discriminability). We report zero-shot and few-shot Formal Direct, Natural-Language Direct, and Cross-Track NL-to-formal conditions. Each candidate is scored by the fixed validity-gated composite defined in
Appendix~\ref{app:formal}, using the same evaluator across all completed
conditions. Difficulty controls change world construction; robustness perturbations preserve the hidden bridge and vary only presentation.

\begin{figure*}[t]
\centering
\includegraphics[width=0.96\textwidth]{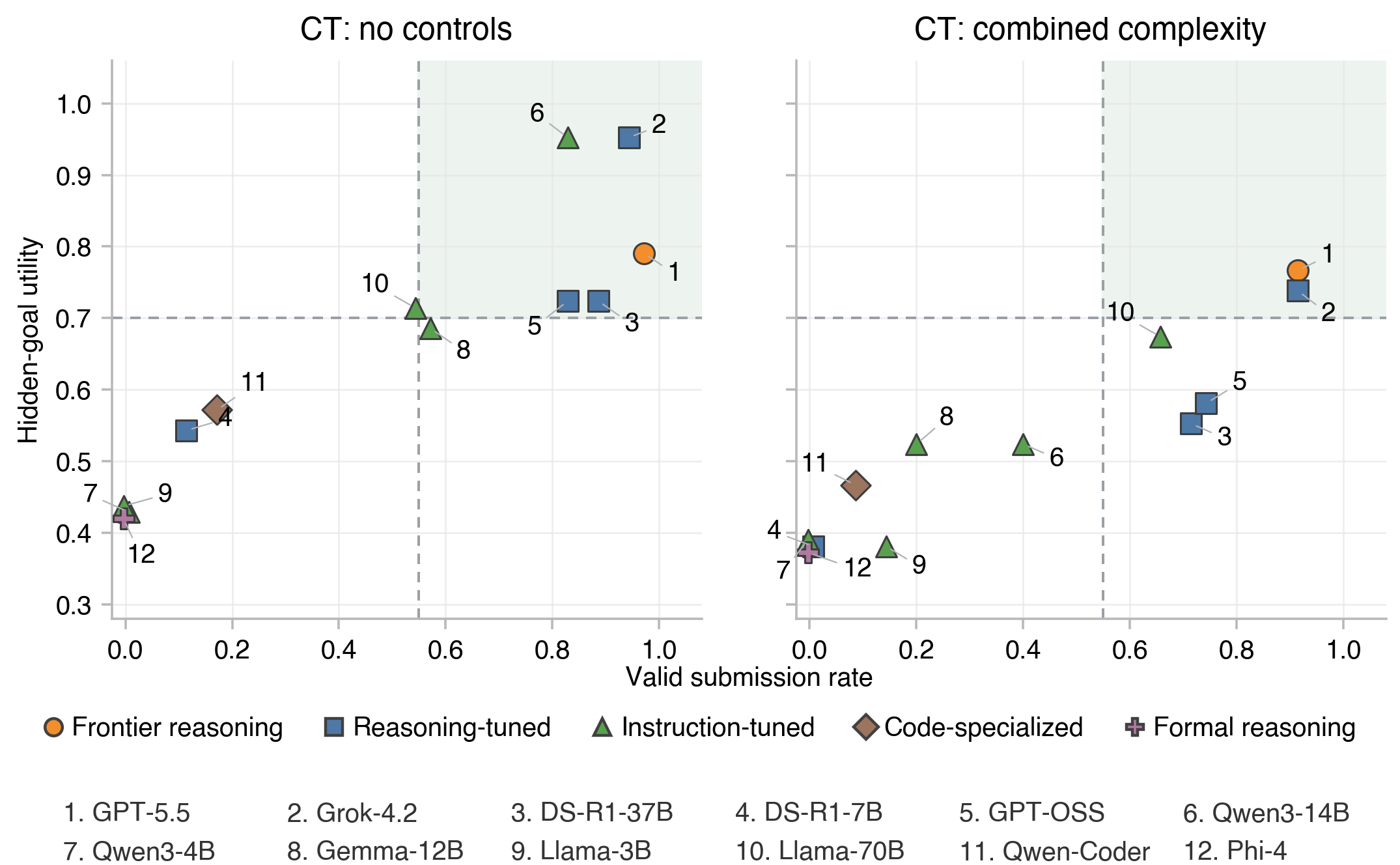}
\caption{Stage 1 Cross-Track difficulty-control diagnostic.
The same 35-world development slice is evaluated under CT with no injected
controls (C0, left) and with an introduced combined-complexity control (right).
The combined control jointly applies deeper target obligations,
typed width, auxiliary islands, decoys, abstraction-chain pressure,
alpha-renaming, and public-order reversal. Axes show valid-submission rate and
hidden-goal utility; dashed lines mark the fixed reference thresholds
(0.55 validity, 0.70 utility). Colors and marker shapes encode the
Table~\ref{tab:appendix_stage1_model_taxonomy} profile.}
\label{fig:nl_diagnostic_quadrant}
\end{figure*}

\subsection{Scoring}
\label{sec:scoring}
At the conceptual level, the composite score measures the proposed bridge
$\hat{B}$ as
\[
\begin{aligned}
\mathrm{Score}(\hat{B}) =
{}& \mathbf{1}_{\mathrm{valid}}
\bigl(
\alpha U + \beta\,\mathrm{Comp} + \gamma\,\mathrm{Bridge} \\
&\quad + \delta\,\mathrm{Novelty}
\bigr)
- \lambda\,\mathrm{Size}(\hat{B}),
\end{aligned}
\]
where $U$ is hidden-goal utility, $\mathrm{Comp}$ is size-aware compression,
$\mathrm{Bridge}$ is behavioral agreement with the bridge role, and
$\mathrm{Novelty}$ rewards abstraction beyond visible-symbol restatement.
This objective makes formal admissibility, downstream usefulness, and compact
abstraction the central measurement targets, rather than exact recovery of a
particular latent surface form.
Appendix~\ref{app:formal} gives the experimental score used in this paper and
the component-level definitions.

\begin{table*}[t]
\centering
\small
\setlength{\tabcolsep}{4pt}
\renewcommand{\arraystretch}{1.18}
\begin{tabularx}{\textwidth}{@{}l >{\raggedright\arraybackslash}X >{\raggedright\arraybackslash}p{0.19\textwidth} >{\raggedright\arraybackslash}p{0.24\textwidth}@{}}
\toprule
& \multicolumn{2}{c}{\textbf{Model side}} & \textbf{Evaluator side} \\
\cmidrule(lr){2-3}\cmidrule(l){4-4}
\textbf{Condition} & \textbf{Model-visible fields \textnormal{(input)}} & \textbf{Model output} & \textbf{Post-generation step} \\
\midrule
FD & Public formal view, in ABW DSL: signature, axioms, visible facts/theorems, and visible goals & Formal ABW DSL bridge & None (identity) \\
\addlinespace[3pt]
NLD & Public natural-language track of the same ABW world & Controlled natural-language Definition/Lemma or Mapping blocks & Deterministic grammar parse and public-label substitution; no repair or inference \\
\addlinespace[3pt]
CT & Same natural-language evidence as NLD, plus the formal output vocabulary it needs to answer directly in ABW DSL & Formal ABW DSL bridge & None (identity) \\
\bottomrule
\end{tabularx}
\caption{Operational contracts for the three completed conditions (FD, NLD,
CT), which differ only in representation. All three
withhold the same private evaluator data---hidden goals, the gold bridge, and
evaluator fixtures---and score the (converted) ABW DSL bridge with the same
validity-gated evaluator.}
\label{tab:condition_contracts}
\end{table*}

\begin{table*}[t]
\centering
\small
\renewcommand{\arraystretch}{0.95}
\begingroup
\setlength{\tabcolsep}{0.9pt}
\renewcommand{\arraystretch}{1.06}
\begin{tabular}{@{}lcccccc@{}}
\toprule
\textbf{Family} & \shortstack{\textbf{FD}\\\textbf{zero}} &
\shortstack{\textbf{FD}\\\textbf{few}} &
\shortstack{\textbf{NLD}\\\textbf{zero}} &
\shortstack{\textbf{NLD}\\\textbf{few}} &
\shortstack{\textbf{CT}\\\textbf{zero}} &
\shortstack{\textbf{CT}\\\textbf{few}} \\
\midrule
Analogy & \textbf{50/50;0.863} & \textbf{50/50;0.863} & \textbf{50/50;0.863} & \textbf{50/50;0.863} & \textbf{50/50;0.863} & \textbf{50/50;0.863} \\
Invariant & 26/50;0.349 & 39/50;0.467 & 43/50;0.504 & 49/50;0.558 & 50/50;0.566 & \textbf{50/50;0.567} \\
Lemma invention & 47/50;0.610 & \textbf{50/50;0.711} & 50/50;0.695 & \textbf{50/50;0.711} & 50/50;0.627 & \textbf{50/50;0.711} \\
Predicate invention & 49/50;0.229 & 50/50;0.703 & 47/50;0.349 & \textbf{50/50;0.806} & 50/50;0.244 & 50/50;0.562 \\
Multi-step theory creation & 17/50;0.167 & 50/50;0.666 & 50/50;0.671 & \textbf{50/50;0.722} & 50/50;0.668 & 50/50;0.719 \\
Normal form & 45/50;0.552 & 49/50;0.684 & 44/50;0.533 & 50/50;0.685 & 50/50;0.553 & \textbf{50/50;0.703} \\
Quotient abstraction & 1/50;0.012 & 50/50;0.671 & 39/50;0.426 & \textbf{50/50;0.694} & 49/50;0.565 & 50/50;0.693 \\
\midrule
\textbf{Overall} & 235/350;0.398 & 338/350;0.681 &
323/350;0.577 & \textbf{349/350;0.720} & 349/350;0.584 &
350/350;0.688 \\
\bottomrule
\end{tabular}
\endgroup
\caption{Completed Stage 2 family grid for OpenAI GPT-5.5.
Each family contributes 50 public-test worlds to each full cell.
Entries report valid submissions and mean composite score as
\emph{valid/50; score}. Overall entries use \emph{valid/350; score}. Bold
entries mark the best mean score within each family or overall row. FD is
Formal Direct, NLD is Natural-Language Direct, and CT is Cross-Track
NL-to-formal.}
\label{tab:stage2_direct_family_grid}
\end{table*}

\section{Empirical Analysis}
\label{sec:experiments}

\subsection{Stage 1 Model Selection}

\textbf{Stage~1 selects a primary model, not a leaderboard winner.}
It serves two resource-bounded purposes: first, to choose a sufficiently
capable primary model on a small Formal Direct development slice; second, to
sanity-check on the same slice that an introduced combined-complexity control
produces measurable degradation before running the full Stage~2 grid.
We evaluate 12 frontier, hosted, internal, and open-weight systems on a
35-world Formal Direct development slice (5 worlds per family). GPT-5.5 has
the strongest validity, utility, and score tradeoff: 21/35 valid submissions,
0.867 utility, and 0.418 mean composite score, ahead of Grok~4.2 Reasoning
(20/35, 0.762, 0.372). We therefore freeze GPT-5.5 as the primary Stage~2 model.
Figure~\ref{fig:nl_diagnostic_quadrant} shows that the introduced
\textbf{combined-complexity control shifts systems left and down relative to C0,
confirming that jointly introduced complexity exposes capability limits beyond
the original selection}. Appendix~\ref{app:model-coverage} gives
the model taxonomy and scale coverage; Appendix~\ref{app:stage1-results}
reports the full Formal Direct results and the C0 versus combined-control
comparison.

\subsection{Stage 2 Direct- and Cross-Track Results}

Stage~2 uses GPT-5.5 as the primary model on seven paper-core families,
with 50 public-test worlds per family ($n=350$ per condition). Formal Direct (FD)
maps the public formal view to ABW DSL. Natural-Language Direct (NLD) maps the
public rendered view to a controlled natural-language bridge. A deterministic,
non-generative converter then resolves only declared public surface labels and
translates the controlled text to ABW DSL for the unchanged evaluator;
conversion failure is an invalid submission with zero score. Cross-Track (CT)
maps the same public natural-language evidence directly to formal ABW DSL.
In every few-shot condition, each public-test target receives exactly two solved
development examples from the same bridge family; examples from other families
and from the public-test split are excluded.
Table~\ref{tab:condition_contracts} makes the representation contracts explicit.

Table~\ref{tab:stage2_direct_family_grid} reports the primary GPT-5.5 grid.
Appendix~\ref{app:prompts} gives all six prompt programs;
Appendix~\ref{app:stage2-method-metrics} provides the validity-score geometry
(Figure~\ref{fig:family_validity_score_quadrants}) and full component metrics
(Table~\ref{tab:appendix_stage2_method_family_metrics}).

\begin{figure*}[t]
\centering
\includegraphics[width=0.96\textwidth]{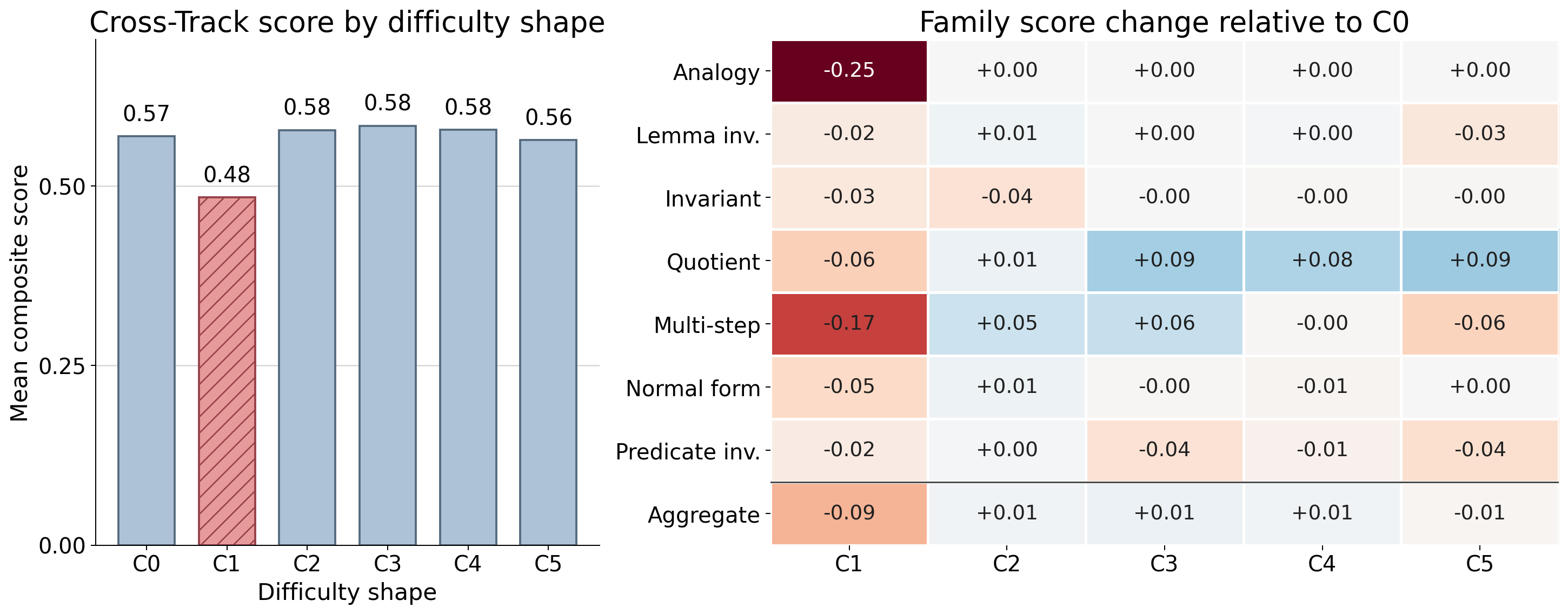}
\caption{Paired difficulty controls reveal shape-specific failure
modes: C1, which adds proof or transport obligations, has the lowest
macro-family Cross-Track score (0.484) and validity (94.4\%).
Left: macro-family GPT-5.5 Cross-Track score by difficulty
shape, with C1 highlighted as the lowest-score condition.
Right: family-level score change relative to C0. The intended bridge is fixed
across variants: C1 changes downstream obligations, while C2-C5 change the
public task.}
\label{fig:paired_difficulty_all_family}
\end{figure*}

\subsection{Representation-Contract Evidence for RQ1 and RQ2}
\textbf{Validity, utility, and bridge quality dissociate.}
Zero-shot FD yields 235/350 valid submissions and mean score 0.398; NLD yields 323/350 and 0.577. Raw hidden-goal utility remains similar (0.695 versus 0.826), while mean proof-cost reduction rises from 0.264 to 0.393. Because \textbf{hidden-goal utility is nearly unchanged, the representation effect appears in bridge construction rather than goal coverage}: NLD produces far more valid candidates and a larger mean proof-cost reduction on the same hidden-goal set. Few-shot NLD reaches 349/350 validity and score 0.720. 

NLD and CT receive the same natural-language evidence but differ in output format. Their zero-shot performance is similar, but few-shot examples benefit NLD more strongly. NLD improves from 323/350 valid outputs, a mean score of 0.577, and utility of 0.826 to 349/350, 0.720, and 0.966, respectively; CT improves from 349/350, 0.584, and 0.804 to 350/350, 0.688, and 0.906. Thus, the score and utility gains are larger for NLD ((+0.143) and (+0.141)) than for CT ((+0.105) and (+0.103)). 

FD and CT share the same formal output contract and evaluator but differ in input representation. On matched zero-shot worlds, CT increases the mean composite score by $0.186$ (family-stratified 95\% CI $[0.166, 0.205]$) and validity by $32.6$ percentage points ($[29.4, 35.7]$), while utility remains nearly unchanged (0.695 for FD versus 0.804 for CT). \textbf{The main FD–CT difference therefore lies in producing valid, higher-scoring bridges rather than reaching more hidden goals;} paired uncertainty estimates are reported in Appendix~\ref{app:paired-uncertainty}.

\textbf{Family structure is discriminative.}
The expected family order by difficulty is refined rather than confirmed. Analogy remains at
0.863 in every cell. Predicate invention is weak in zero-shot FD and NLD
(0.229 and 0.349) but rises to 0.806 with representation-matched NLD examples;
normal form and quotient abstraction likewise improve to 0.685 and 0.694.
Multi-step reaches 0.671 in zero-shot and 0.722 in few-shot NLD but 0.719 in few-shot CT.
Family difficulty therefore depends on bridge type, output contract, and
demonstration regime. Across conditions, validity alone does not imply
compressed hidden-goal reasoning.

\textbf{Across-model trends.} Full Llama~3.3 70B Instruct FP8 and
Grok~4.20 Reasoning grids (Appendix~\ref{app:model-coverage}) reproduce
aggregate few-shot gains in all three tracks, supporting consistency across
model families within ABW. Representation rankings vary: their best
few-shot scores occur in FD, versus NLD for GPT-5.5.

\begin{table}[t]
\centering
{\footnotesize
\setlength{\tabcolsep}{3pt}
\renewcommand{\arraystretch}{1.02}
\begin{tabularx}{\linewidth}{p{0.08\linewidth}p{0.20\linewidth}X}
\toprule
Code & Shape & Intervention pattern \\
\midrule
C0 & Recoverable base & Source world before paired shape controls \\
C1 & Target extension & Added proof/transport obligation; bridge fixed \\
C2 & Wide typed bridge & Auxiliary sort, extra symbols, and wider typed surface \\
C3 & Multi-island bridge & Typed auxiliary island with sparse public evidence \\
C4 & Distractor field & Auxiliary island plus theorem-shaped decoys \\
C5 & Abstraction chain & Staged proxy concepts that must be composed in sequence \\
\bottomrule
\end{tabularx}
}
\caption{C0-C5 difficulty-shape contract.
C1-C5 are independent interventions on the same source world.}
\label{tab:difficulty_shape_contract}
\end{table}

\subsection{Difficulty-Control Evidence for RQ3}
Stage~2 leaves a wide gap between families: analogy is solved in all 50
zero-shot FD worlds (mean score 0.863), while multi-step reaches 17/50 valid
submissions and 0.167. RQ3 asks which kind of generator pressure creates that
gap. We rewrite a family-stratified sample of 50 source worlds under six shape
conditions, C0-C5 ($300$ condition-world evaluations; C0 reuses completed CT
records, so C1-C5 cost $250$ new calls). The hidden bridge is the same across
the six variants, so Figure~\ref{fig:paired_difficulty_all_family} measures
instance-shape sensitivity with the intended bridge fixed.
Appendix~\ref{app:difficulty-shapes},
Figure~\ref{fig:qualitative_difficulty_schematic}, gives an easy-hard
schematic.

\textbf{Difficulty is shape-sensitive, not scalar.} C1-C5 are independent
interventions (Table~\ref{tab:difficulty_shape_contract}). C1 holds the bridge
fixed and adds downstream proof obligations: non-analogy worlds gain public
axiom chains and a deeper hidden goal with a world-specific budget; analogy
gains a public source-theory theorem and transport fixture. Existing goals
and their budgets remain unchanged. C2-C5 add public symbols, islands,
decoys, or staged proxies. \textbf{C1 tests downstream proving with a fixed
bridge.} Analogy is unchanged under C2-C5 and shows the largest C1 loss.

\textbf{Only C1 has a measurable effect.} C1 takes the macro-family CT score
from 0.569 to 0.484, a paired drop of $-0.085$ (95\% CI $[-0.133,-0.038]$) and
the only interval in the probe that excludes zero. C2, C3, C4, and C5 land at
$+0.008$, $+0.015$, $+0.009$, and $-0.005$, all four intervals falling inside
$[-0.038,+0.045]$. Those small positive numbers are therefore sampling noise at
$n=50$, not evidence that extra public material helps. No validity interval
clearly excludes zero either, C1 included ($-3.8$ points, $[-11.2,+3.6]$), so
score is the one effect we can rely on. Descriptively, the C1 loss sits in
analogy ($-0.249$) and multi-step ($-0.171$). Full paired intervals are
reported in Appendix~\ref{app:paired-uncertainty}.

\subsection{Robustness Evidence for RQ4}
RQ4 is tested by paired perturbations on every public-test world: alpha-renaming,
axiom-order shuffle, natural-language paraphrase, and distractor insertion
($1{,}400$ perturbed targets per completed FD or CT contract; $2{,}800$ total).
Unlike difficulty controls, perturbations keep
the target bridge fixed and vary only the public presentation. Appendix~\ref{app:stage2-full-result-tables},
Table~\ref{tab:stage2_gpt55_direct_track_robustness},
reports original-minus-perturbed deltas, so positive values indicate lower
perturbed performance. 

\textbf{GPT-5.5 is aggregate-stable but not invariant.} FD changes are small
and sometimes improve after reordered or paraphrased public presentations. CT
is also stable: alpha-renaming gives the largest score drop, from 0.584 to
0.571, while axiom-order shuffle, distractors, and paraphrase are near zero. RQ4
is therefore refined: in the completed FD/CT robustness runs, symbol renaming
is more damaging than extra text or paraphrase. True NLD robustness remains
outside the resource-bounded scope.

\subsection{Metric Diagnostics for RQ5}
\textbf{The metric vector is not redundant.} Family-stratified bootstrap
intervals ($B=2{,}000$) show separated representation regimes: FD validity,
utility, and total score are 0.671 [0.637, 0.703], 0.695 [0.669, 0.720], and
0.398 [0.377, 0.418]. NLD gives 0.923 [0.897, 0.949], 0.826 [0.798,
0.852], and 0.577 [0.558, 0.596], while CT gives 0.997 [0.991, 1.000],
0.804 [0.786, 0.820], and 0.584 [0.573, 0.593]. Metric correlations flag
expected redundancy around validity-gated quantities (5 pairs in FD, 2 in
NLD, and 2 in CT at $|\rho|\geq 0.7$). The utility--score correlation is low
under formal input and rises with representation ($\rho=0.528$ FD, 0.621 NLD,
and 0.735 CT); it reaches the redundancy threshold only in CT, where
near-universal validity (0.997) lets the composite track utility, while every
other metric stays below threshold in all three conditions.
Appendix~\ref{app:metric-correlations}
summarizes the FD, NLD, and CT correlation evidence. Thus \textbf{ABW
distinguishes validity, hidden-goal usefulness, and bridge quality rather than
collapsing to hidden-goal success alone.}

\noindent\textbf{Implementation Details.}
ABW is fully synthetic and anonymous. The implementation includes deterministic
verification, paired formal/NL views, the frozen controlled-NL converter,
evaluator code, seed-controlled generation, run logs, prompts, and tests;
implementation details are in Appendix~\ref{app:implementation}.

\section{Related Work}
\noindent \textbf{Given-vocabulary mathematical reasoning.}
Generative language models for automated theorem proving \cite{polu2020} and
cross-system formal benchmarks such as MiniF2F \cite{zheng2021} test reasoning
over fixed symbolic vocabularies. Autoformalization - translating informal
mathematics into proof assistants - is evaluated by ProofNet
\cite{azerbayev2023} and explored via LLM-based formalization assistants
\cite{agrawal2022}. ATG \cite{lin2024} benchmarks automated theorem generation
specifically; \citet{li2024survey} survey deep learning approaches
to theorem proving, covering neural premise selection, proof search, and
autoformalization across multiple proof assistants.
MATH and GSM8K \cite{hendrycks2021math,cobbe2021gsm8k} test manipulation of
known concepts in natural language. ABW changes the unit of evaluation: the
organizing concept is hidden, and a candidate is scored by whether it makes
private goals cheaper rather than by visible-goal success alone.

\noindent \textbf{Abstraction, analogy, and controlled generalization.}
\citet{chollet2019} frames intelligence measurement around
knowledge-light abstraction, operationalized in successive ARC benchmarks
\cite{arcagi3}. SCAN \cite{lake2018scan} and COGS \cite{kim2020cogs} stress-test
compositional generalization in sequence models and semantic interpretation
respectively; Bongard-LOGO \cite{nie2020} targets human-level concept learning
from symbolic figures. \citet{mitchell2021} argues that abstraction and
analogy-making deserve direct challenge problems of their own. ABW adopts this
knowledge-light style but makes the target machine-checkable via hidden bridges
and private goals.

\noindent \textbf{Concept and library learning.}
The ILP tradition - surveyed by \citet{cropper2022ilp30} and extended to
predicate invention by \citet{cropper2021} - makes latent predicates
first-class objects. \citet{evans2018dilp} introduce a differentiable ILP
variant that learns explanatory rules from noisy data. \citet{colton2002}
automates theory formation in pure mathematics via the HR system. DreamCoder
\cite{ellis2021dreamcoder} bootstraps program synthesis through wake-sleep
library learning, extended in \citet{ellis2023library}. ABW is
closest to this line but is an LLM-facing evaluation resource rather than a
library-learning system. Appendix~\ref{app:positioning},
Table~\ref{tab:positioning}, gives the compact
comparison, following the principle that creativity tests should define the
target capability before operationalizing it \cite{jordanous2012}.

\section{Conclusion}
We introduce ABW, a synthetic benchmark and dataset for conceptual bridge
formation, one component of mathematical computational creativity. Complete
worlds are stripped of a useful bridge and hidden goals to create synchronized
formal and natural-language tasks; deterministic scoring tests whether proposed
bridges are valid and reduce hidden-goal reasoning cost across seven families.

The primary GPT-5.5 experiments show that bridge recovery depends on
representation and family. Holding formal output and the evaluator fixed, CT's
natural-language input produces 349/350 valid submissions and mean score 0.584,
versus 235/350 and 0.398 for FD's formal input, while analogy stays at ceiling
in every cell. Among five paired controls, only C1's additional proof and
transport obligations lower performance, so the controls diagnose
family-specific sensitivities rather than a universal difficulty ordering. Both tracks stay
stable under semantics-preserving perturbations apart from alpha-renaming.
Validity and utility dissociate across conditions, so the metric vector is not
redundant, though this does not establish external metric validity.

Extending ABW to multi-agent bridge invention and broader bridge families
remains a primary direction for future work. Because ABW currently measures
abstraction within synthetic family schemas and its scoring protocol, testing
transfer to mathematical creativity in natural practice will require real
mathematical proofs and an expanded taxonomy of proof-relative bridges.

\section{Limitations}
ABW isolates bridge formation in synthetic worlds; transfer to natural
mathematical creativity remains untested. Results may depend on prompt
format, evaluator weights, and family schemas
(Appendix~\ref{app:threats-validity}). Stage~2 covers three model families;
difficulty, robustness, and statistical diagnostics remain focused on GPT-5.5.

\section*{Acknowledgments}
We gratefully acknowledge that this work was carried out within the
Horizon Europe Marie Sk\l{}odowska-Curie Actions Doctoral Network GenAIDE
(Grant Agreement No.\ 101226927). This work has also received funding from the
Swiss State Secretariat for Education, Research and Innovation (SERI).

\bibliography{main}

\appendix

\setcounter{topnumber}{3}
\setcounter{dbltopnumber}{3}
\setcounter{totalnumber}{5}
\renewcommand{\topfraction}{0.95}
\renewcommand{\dbltopfraction}{0.95}
\renewcommand{\textfraction}{0.05}
\renewcommand{\floatpagefraction}{0.80}
\renewcommand{\dblfloatpagefraction}{0.80}
\makeatletter
\setlength{\@fptop}{0pt}
\setlength{\@dblfptop}{0pt}
\setlength{\@fpsep}{12pt}
\setlength{\@dblfpsep}{12pt}
\makeatother

\section{Formal Definitions and Scoring}
\label{app:formal}

\subsection{ABW Instance Definition}
An ABW instance is a tuple
\[
W = (\Sigma, A, E, L, G, B^*),
\]
where $\Sigma$ is a typed signature of sorts, functions, predicates, and constants; $A$ is a set of axioms; $E$ is evidence such as examples, counterexamples, traces, or finite-model observations; $L$ is a visible library of definitions and lemmas; $G$ is a set of visible and hidden goals; and $B^*$ is a private bridge object.

The hidden bridge may contain any combination of the following parts:
\[
B^* = (\Delta^*, \Lambda^*, M^*),
\]
where $\Delta^*$ denotes hidden definitions, $\Lambda^*$ hidden lemmas or theorems, and $M^*$ an optional mapping between two subtheories.

The model observes only the public view
\[
V = (\Sigma, A, E, L, G_{\mathrm{vis}})
\]
and returns a candidate bridge
\[
\hat{B} = (\hat{\Delta}, \hat{\Lambda}, \hat{M}, \hat{P}),
\]
where $\hat{P}$ denotes machine-checkable proofs or proof sketches in the target DSL. 

\subsection{Difficulty Features and Shapes}
\label{app:difficulty-shapes}
A \emph{difficulty feature} is a single generator-side stress dimension in the
world, such as depth, sparsity, distractor pressure, or surface obfuscation
(Table~\ref{tab:difficulty_controls}). A \emph{difficulty shape} is a
bundle of such features used to create a diagnostic profile. The distinction
keeps two design choices separate: features define the generator vocabulary,
whereas shapes define the paired interventions.

\begin{table}[t]
\centering
\small
\setlength{\tabcolsep}{4pt}
\renewcommand{\arraystretch}{1.04}
\begin{tabularx}{\linewidth}{p{0.32\linewidth}X}
\toprule
Feature & Effect on the world \\
\midrule
Definition depth & Number of nested connectives, quantifiers, or composed functions in the hidden bridge \\
Arity and sort count & Whether the bridge is unary, binary, relational, or spans multiple sorts \\
Island count & Number of weakly connected subtheories that must be linked \\
Distractor density & Number of plausible but unhelpful candidate abstractions \\
Evidence sparsity & Amount of public evidence hinting at the bridge \\
Proof gap & Difference in proof cost with and without the bridge \\
Abstraction chain length & Number of concepts that must be invented in sequence \\
Template novelty & Whether the latent schema family is seen during training \\
Surface obfuscation & Symbol renaming, axiom reordering, dualization, and paraphrase variation \\
\bottomrule
\end{tabularx}
\caption{Main generator-side difficulty features used to shape ABW worlds.}
\label{tab:difficulty_controls}
\end{table}

Adding many high-intensity features at once can turn a
recoverable bridge-invention problem into underdetermined theory search. The feature and shape controls are therefore designed to narrow the gap between clean synthetic ABW instances and the noisier, underspecified inference problems that arise in natural-language
mathematical reasoning.

\paragraph{Shapes.}
The C0-C5 difficulty-shape specification is
Table~\ref{tab:difficulty_shape_contract}. When shapes are used in the paired
Cross-Track probe, the hidden bridge is kept fixed and the public
world is regenerated from the same source with one shape applied at a time.
Thus C1-C5 are independent interventions rather than cumulative steps.
In non-analogy worlds, C1 adds public axiom chains and new predicates leading
to an additional, deeper hidden goal with a world-specific budget. Existing
goals and their budgets remain unchanged. In analogy, C1 instead adds a
public source-theory theorem with a corresponding transport fixture.
Neither the hidden bridge nor the gold solution changes; C1 increases
downstream proof or transport demands rather than bridge-definition depth.

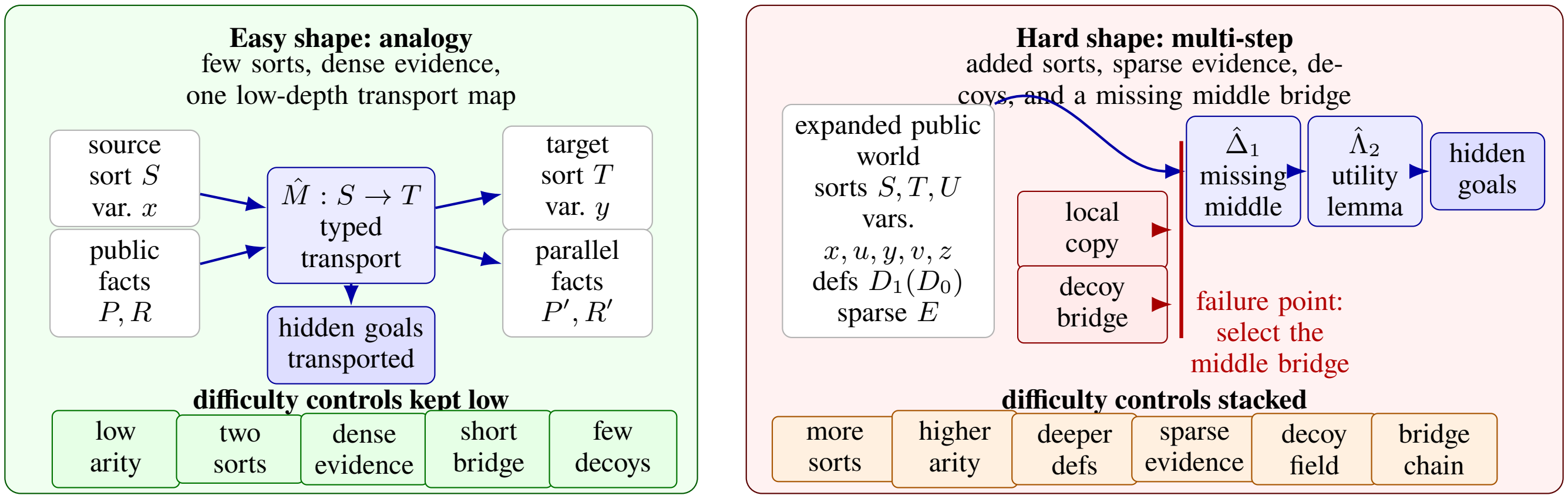
\begin{figure*}[t]
\centering
\begin{tikzpicture}[
  >=Latex,
  every node/.style={font=\footnotesize},
  title/.style={font=\small\bfseries, align=center},
  theory/.style={rectangle, rounded corners=3pt, draw=gray!60,
    fill=white, text width=1.45cm, minimum height=0.82cm, align=center},
  bridge/.style={rectangle, rounded corners=3pt, draw=blue!60!black,
    fill=blue!8, text width=1.65cm, minimum height=0.76cm, align=center},
  feature/.style={rectangle, rounded corners=2pt, draw=green!45!black,
    fill=green!10, text width=1.20cm, minimum height=0.46cm, align=center},
  hardfeature/.style={rectangle, rounded corners=2pt, draw=orange!65!black,
    fill=orange!12, text width=1.18cm, minimum height=0.46cm, align=center},
  wrong/.style={rectangle, rounded corners=2pt, draw=red!55!black,
    fill=red!8, text width=1.45cm, minimum height=0.54cm, align=center},
  arr/.style={->, thick, draw=blue!65!black},
  weakarr/.style={->, thick, dashed, draw=red!65!black}
]

\fill[green!6, rounded corners=5pt] (0,-2.45) rectangle (7.8,3.05);
\draw[green!35!black, rounded corners=5pt] (0,-2.45) rectangle (7.8,3.05);
\node[title] at (3.9,2.66) {Easy shape: analogy};
\node[align=center, text width=6.4cm] at (3.9,2.19)
  {few sorts, dense evidence, one low-depth transport map};

\node[theory] (as) at (1.35,1.10) {source\\sort $S$\\var. $x$};
\node[theory] (at) at (6.45,1.10) {target\\sort $T$\\var. $y$};
\node[theory] (af) at (1.35,-0.08) {public\\facts\\$P,R$};
\node[theory] (ag) at (6.45,-0.08) {parallel\\facts\\$P',R'$};
\node[bridge] (ab) at (3.90,0.57) {$\hat M:S\to T$\\typed\\transport};
\draw[arr] (as) -- (ab);
\draw[arr] (ab) -- (at);
\draw[arr] (af) -- (ab);
\draw[arr] (ab) -- (ag);
\node[bridge, fill=blue!13] (agoal) at (3.90,-0.78)
  {hidden goals\\transported};
\draw[arr] (ab) -- (agoal);

\node[align=center, font=\footnotesize\bfseries] at (3.9,-1.42)
  {difficulty controls kept low};
\node[feature] at (1.25,-1.95) {low\\arity};
\node[feature] at (2.65,-1.95) {two\\sorts};
\node[feature] at (4.05,-1.95) {dense\\evidence};
\node[feature] at (5.45,-1.95) {short\\bridge};
\node[feature] at (6.85,-1.95) {few\\decoys};

  \fill[red!5, rounded corners=5pt] (8.35,-2.45) rectangle (17.55,3.05);
  \draw[red!35!black, rounded corners=5pt] (8.35,-2.45) rectangle (17.55,3.05);
  \node[title] at (12.95,2.66) {Hard shape: multi-step};
  \node[align=center, text width=7.2cm] at (12.95,2.19)
  {added sorts, sparse evidence, decoys, and a missing middle bridge};

\node[theory, text width=2.15cm, minimum height=1.65cm] (bpub) at (9.95,0.62)
  {expanded public\\world\\sorts $S,T,U$\\vars. $x,u,y,v,z$\\defs $D_1(D_0)$\\sparse $E$};
\node[wrong] (bw1) at (12.25,0.52) {local\\copy};
\node[wrong] (bw2) at (12.25,-0.32) {decoy\\bridge};
  \node[bridge, text width=1.05cm] (bb1) at (13.95,1.18) {$\hat\Delta_1$\\missing\\middle};
  \node[bridge, text width=1.05cm] (bb2) at (15.32,1.18) {$\hat\Lambda_2$\\utility\\lemma};
  \node[bridge, fill=blue!13, text width=1.05cm] (bgoal) at (16.70,1.18)
  {hidden\\goals};

\draw[weakarr] (bw1.east) -- (13.15,0.52);
\draw[weakarr] (bw2.east) -- (13.15,-0.32);
\draw[arr] (bpub.north east) to[out=28,in=180] (bb1.west);
\draw[arr] (bb1) -- (bb2);
\draw[arr] (bb2) -- (bgoal);
\draw[red!70!black, very thick] (13.25,-0.70) -- (13.25,1.52);
\node[align=center, text width=2.05cm, text=red!70!black] at (14.25,-0.66)
  {failure point:\\select the\\middle bridge};

  \node[align=center, font=\footnotesize\bfseries] at (12.95,-1.42)
  {difficulty controls stacked};
\node[hardfeature] at (9.35,-1.95) {more\\sorts};
\node[hardfeature] at (10.70,-1.95) {higher\\arity};
\node[hardfeature] at (12.05,-1.95) {deeper\\defs};
\node[hardfeature] at (13.40,-1.95) {sparse\\evidence};
\node[hardfeature] at (14.75,-1.95) {decoy\\field};
\node[hardfeature] at (16.10,-1.95) {bridge\\chain};
\end{tikzpicture}
\caption{Easy and hard qualitative difficulty shapes. Analogy-like
worlds expose a compact typed transport signal; multi-step-like worlds add
width, sparse evidence, distractors, and a missing intermediate bridge.}
\label{fig:qualitative_difficulty_schematic}
\end{figure*}

\subsection{Experimental Score Used in This Paper}
All experiments use the same validity gate and the same fixed component
weights. An invalid candidate receives score zero. For the six non-analogy
families, the score combines
task utility $U$ (hidden-goal solve rate), proof-cost reduction $R$,
size-aware compression $C$, bridge semantic agreement $B$, novelty $N$, and
minimality $M$. The non-analogy composite score is
\[
\begin{aligned}
\mathrm{Score}_{\mathrm{NA}}(\hat{B})={}&
\mathbf{1}_{\mathrm{valid}}\bigl(
0.30U + 0.20R + 0.10C\\
&\quad + 0.20B + 0.10N + 0.10M
\bigr).
\end{aligned}
\]

Analogy is different because the bridge is a typed mapping between two
theories, not a new proof-saving definition or lemma inside one theory. We
therefore score theorem transport directly and do not use proof-cost reduction,
compression, or novelty:
\[
\begin{aligned}
\mathrm{Score}_{\mathrm{ana}}(\hat{B}) =
{}& \mathbf{1}_{\mathrm{valid}} \bigl(
0.55U \\
&\quad + 0.30B + 0.15M
\bigr).
\end{aligned}
\]

\subsection{Scoring Components}
\noindent \textbf{Validity gate.} The validity gate first checks whether the
evaluator can recover a candidate bridge from the response and parse/type-check
it against the public task:
\[
\mathbf{1}_{\mathrm{valid}}(\hat{B})=
\begin{cases}
1, & \text{retrievable and parseable},\\
0, & \text{otherwise}.
\end{cases}
\]
Outputs that are malformed, unrecoverable, ill typed, use private names, or are
rejected by the verifier receive zero score.

\noindent \textbf{Hidden-goal utility.} Let $\mathcal{G}_h$ be the hidden goals
and $b_g$ the goal budget ($b_g=\infty$ when unspecified). For a hidden goal
$g$, $C_{\hat{B}}(g)$ is the proof length with the candidate bridge available:
the number of inference steps in the deterministic reference derivation for
$g$. Utility is the hidden-target solve rate,
\[
U(\hat{B})=
\frac{1}{|\mathcal{G}_h|}
\sum_{g\in\mathcal{G}_h}
\mathbf{1}\!\left[C_{\hat{B}}(g)\leq b_g\right],
\]
where unproved goals fail the indicator. Thus $U$ measures the fraction of
held-out goals solved within budget after adding $\hat{B}$.
Here $U$ is an ungated solved-status diagnostic. Proof-cost reduction $R$
measures candidate-attributable improvement, and the composite gates all
component credit by validity.

\noindent \textbf{Proof-cost reduction.} Let $C_{\mathrm{base}}(g)$ be the same
proof-length measurement without the candidate bridge. Proof economy is
\[
R(\hat{B})=
\frac{\sum_{g\in\mathcal{G}_h}
\max\!\left(0,C_{\mathrm{base}}(g)-C_{\hat{B}}(g)\right)}
{\sum_{g\in\mathcal{G}_h}C_{\mathrm{base}}(g)},
\]
with zero assigned when the denominator is zero; it separates conceptual
shortcuts from brute-force direct derivations.

\noindent \textbf{Compression.} Let $s(\hat{B})$ be the candidate footprint, and
let total proof lengths be
\[
\begin{aligned}
L_{\mathrm{base}} &= \sum_{g\in\mathcal{G}_h} C_{\mathrm{base}}(g),\\
L_{\hat{B}} &= \sum_{g\in\mathcal{G}_h} C_{\hat{B}}(g).
\end{aligned}
\]
Then
\[
C(\hat{B})=
\operatorname{clip}_{[0,1]}
\frac{L_{\mathrm{base}}-L_{\hat{B}}}
{L_{\mathrm{base}}+s(\hat{B})}.
\]
Thus $R$ measures how much proof length is removed, while $C$ discounts the
same saving when it requires a larger introduced bridge.

\noindent \textbf{Bridge semantic agreement.} $B$ rewards behavioral match, not
text match: $a_W$ averages three symmetric Jaccard-overlap components,
definition extensions ($E_W$), lemma/theorem consequences ($Q_W$), and
visible-goal agreement in solved status, budget, and proof length ($V_W$).
With diagnostic worlds $\mathcal{D}$ and
$\bar{a}_{\mathcal{D}}=|\mathcal{D}|^{-1}\sum_{W\in\mathcal{D}}a_W$,
\[
B_{\mathrm{NA}}(\hat{B})=
\begin{cases}
a_{W_0}, & |\mathcal{D}|=0,\\
\tfrac{1}{2}(a_{W_0}+\bar{a}_{\mathcal{D}}), & \text{otherwise}.
\end{cases}
\]
For analogy, $B_{\mathrm{ana}}$ is the fraction of $M^*$ reproduced by
$\hat{M}$:
\[
B_{\mathrm{ana}}(\hat{B})=
\frac{1}{|M^*|}\sum_{x\in\mathrm{dom}(M^*)}\mathbf{1}[\hat{M}(x)=M^*(x)].
\]
A non-gold bridge scores equally well if it induces the same behavior. A
behaviorally distinct but valid abstraction is not capped by a low $B$ either:
$B$ carries only 0.20 of $\mathrm{Score}_{\mathrm{NA}}$ and 0.30 of
$\mathrm{Score}_{\mathrm{ana}}$, while the gold-independent components ($U$,
$R$, $C$, $N$, $M$ for non-analogy; $U$, $M$ for analogy) carry the remaining
0.80 and 0.70. A different route to the hidden goals can therefore still score
highly on utility, compression, and novelty alone.

\noindent \textbf{Novelty.} Novelty measures whether a model introduces a
structurally and behaviourally distinct abstraction rather than merely
restating existing concepts. It does not, by itself, establish conceptual
originality. The implemented score $N$ is a bounded heuristic relative to
the public vocabulary, complementing downstream utility and agreement
with the hidden bridge.
For $\widehat{\Delta}=\mathrm{Def}(\hat{B})$,
$m=|\widehat{\Delta}|$, and $n(d)\in[0,1]$,
\[
N(\hat{B})=
\begin{cases}
0, & m=0,\\
m^{-1}\sum_{d\in\widehat{\Delta}} n(d),
& m>0.
\end{cases}
\]
The alias checks average the largest Jaccard overlap with sort-compatible
public predicates across the bounded, candidate-augmented closure and
diagnostic public ablations. They test behavioral overlap as well as
visible-symbol reuse. Single-atom public-predicate aliases receive zero
at mean overlap $\geq0.999$; alias-like definitions can receive
$0.05$--$0.30$, while structural tiers
reward mixed definitions. In a released regression case, a wrapper of
$R(x,y)$ scores $N=0$, while
$D(x,y):=R(x,y)\land P_0(x)\land P_1(y)$ scores $N=1$.

A conceptually obvious conjunction can therefore attain $N=1$. Human
judgments of novelty or surprise have not been used to validate it. Its non-analogy
weight is $0.10$; lemma-only bridges receive $N=0$, and analogy omits $N$.

\noindent \textbf{Minimality.} $M$ rewards compactness using the same
footprint $s(\hat{B})$:
\[
M(\hat{B})=
\begin{cases}
0, & s(\hat{B})=0,\\
1/s(\hat{B}), & s(\hat{B})>0,
\end{cases}
\]
discouraging verbose encodings without overriding utility or validity.

Together, these components address construct validity directly: \textbf{the
score is validity-gated, utility contributes as a weighted component, semantic
agreement is behavioral rather than surface-template matching, and non-gold
alternatives can score well when they solve hidden goals compactly, validly,
and with meaningful abstraction beyond visible-symbol restatement}.

Table~\ref{tab:scoring_weights} lists the fixed weights used in the paper.
The weights do not change across zero-shot, few-shot, robustness, or later agentic
conditions.

\begin{table}[t]
\centering
\footnotesize
\begingroup
\setlength{\tabcolsep}{2pt}
\renewcommand{\arraystretch}{1.05}
\begin{tabular}{p{0.30\linewidth}rrrrrr}
\toprule
\textbf{World families} & \textbf{U} & \textbf{R} &
\textbf{C} & \textbf{B} & \textbf{N} & \textbf{M} \\
\midrule
Predicate, lemma, invariant, quotient, normal-form, multi-step
& 0.30 & 0.20 & 0.10 & 0.20 & 0.10 & 0.10 \\
Analogy
& 0.55 & 0.00 & 0.00 & 0.30 & 0.00 & 0.15 \\
\bottomrule
\end{tabular}
\endgroup
\caption{Fixed composite-score weights used in this paper.}
\label{tab:scoring_weights}
\end{table}

\noindent \textbf{Reference-score calibration.}
Table~\ref{tab:bridge_reference_scores} reports the composite score
$S_\varnothing$ of an empty candidate and $S^*$ of the gold bridge with
private identifiers renamed to avoid leakage rejection. Each value averages
the same 50 public-test worlds per family used in the paper.
These are reference points for baseline solvability and a generated useful
bridge, not score bounds or a common difficulty scale across families.
A valid non-analogy candidate can receive positive credit from baseline
utility and semantic agreement even when $R=C=0$, so a positive composite
score alone does not establish proof savings.

\input{figures/bridge_reference_scores_table}

\section{Benchmark Families with Clear Examples}
\label{app:families}
This appendix gives one concise worked example for each initial family. 

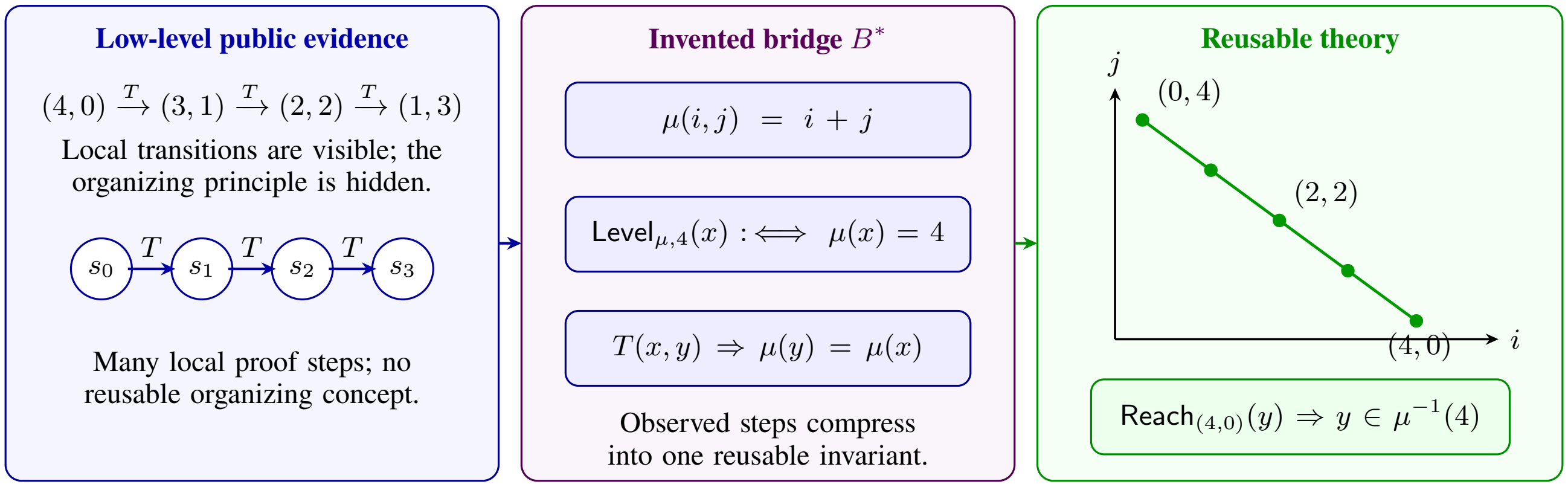
\begin{figure*}[t]
\centering
\begin{tikzpicture}[
  x=1cm,
  y=1cm,
  every node/.style={font=\footnotesize},
  panel/.style={rounded corners=5pt, line width=0.6pt},
  bridgebox/.style={rectangle, rounded corners=4pt,
    draw=blue!55!black, fill=blue!7, line width=0.6pt,
    minimum height=0.82cm, align=center},
  flow/.style={-{Stealth[length=4.5pt,width=4pt]}, line width=0.8pt}
]
\filldraw[panel, draw=blue!55!black, fill=blue!4]
  (0,0) rectangle (5.40,5.20);
\filldraw[panel, draw=violet!60!black, fill=violet!4]
  (5.65,0) rectangle (11.05,5.20);
\filldraw[panel, draw=green!55!black, fill=green!4]
  (11.30,0) rectangle (17.05,5.20);

\node[font=\small\bfseries, text=blue!65!black] at (2.70,4.82)
  {Low-level public evidence};
\node at (2.70,4.15)
  {$(4,0)\xrightarrow{T}(3,1)\xrightarrow{T}(2,2)\xrightarrow{T}(1,3)$};
\node[align=center, text width=4.65cm] at (2.70,3.42)
  {Local transitions are visible; the organizing principle is hidden.};
\foreach \x/\name in {1.05/$s_0$,2.15/$s_1$,3.25/$s_2$,4.35/$s_3$}{
  \node[circle, draw=blue!60!black, fill=white, line width=0.6pt,
    minimum size=0.58cm] at (\x,2.32) {\name};
}
\draw[flow, draw=blue!65!black] (1.34,2.32) -- node[above] {$T$} (1.86,2.32);
\draw[flow, draw=blue!65!black] (2.44,2.32) -- node[above] {$T$} (2.96,2.32);
\draw[flow, draw=blue!65!black] (3.54,2.32) -- node[above] {$T$} (4.06,2.32);
\node[align=center, text width=4.60cm] at (2.70,1.10)
  {Many local proof steps; no reusable organizing concept.};

\node[font=\small\bfseries, text=violet!70!black] at (8.35,4.82)
  {Invented bridge $B^*$};
\node[bridgebox, text width=4.20cm] at (8.35,3.95)
  {$\mu(i,j)=i+j$};
\node[bridgebox, text width=4.20cm] at (8.35,2.70)
  {$\mathsf{Level}_{\mu,4}(x):\!\iff\mu(x)=4$};
\node[bridgebox, text width=4.20cm] at (8.35,1.45)
  {$T(x,y)\Rightarrow\mu(y)=\mu(x)$};
\node[align=center, text width=4.55cm] at (8.35,0.46)
  {Observed steps compress into one reusable invariant.};

\node[font=\small\bfseries, text=green!55!black] at (14.18,4.82)
  {Reusable theory};
\draw[-{Stealth[length=4pt,width=3.5pt]}, line width=0.7pt]
  (12.15,1.55) -- (16.35,1.55) node[right] {$i$};
\draw[-{Stealth[length=4pt,width=3.5pt]}, line width=0.7pt]
  (12.15,1.55) -- (12.15,4.30) node[above] {$j$};
\draw[green!60!black, line width=0.9pt]
  (12.45,3.95) -- (13.20,3.40) -- (13.95,2.85) --
  (14.70,2.30) -- (15.45,1.75);
\foreach \x/\y in {12.45/3.95,13.20/3.40,13.95/2.85,14.70/2.30,15.45/1.75}{
  \fill[green!60!black] (\x,\y) circle (2.1pt);
}
\node[anchor=south west] at (12.48,3.96) {$(0,4)$};
\node[anchor=south west] at (13.98,2.86) {$(2,2)$};
\node[anchor=north west] at (15.00,1.75) {$(4,0)$};
\node[rectangle, rounded corners=4pt, draw=green!55!black,
  fill=green!7, line width=0.6pt, text width=4.35cm,
  minimum height=0.82cm, align=center] at (14.18,0.70)
  {$\mathsf{Reach}_{(4,0)}(y)\Rightarrow y\in\mu^{-1}(4)$};

\draw[flow, draw=blue!60!black] (5.40,2.60) -- (5.65,2.60);
\draw[flow, draw=green!55!black] (11.05,2.60) -- (11.30,2.60);
\end{tikzpicture}
\caption{Conceptual bridge formation as invariant discovery.
The model observes only public evidence: a sequence of local
transitions \((4,0)\xrightarrow{T}(3,1)\xrightarrow{T}(2,2)\xrightarrow{T}(1,3)\).
Direct reasoning treats these as separate transition facts. Bridge-first
reasoning invents a compact organizing concept: the conserved map
\(\mu(i,j)=i+j\), together with the level-set predicate
\(\mathsf{Level}_{\mu,4}(x) :\!\iff \mu(x)=4\)
and the preservation principle \(T(x,y)\Rightarrow \mu(y)=\mu(x)\).
This bridge turns a collection of local observations into a reusable invariant:
all states reachable from \((4,0)\) lie in the fiber \(\mu^{-1}(4)\). Later
reachability and impossibility claims can then be justified at the level of the
invented abstraction rather than by repeatedly expanding the transition chain.}
\label{fig:conceptual_bridge_invariant_discovery}
\end{figure*}

\paragraph{Conceptual bridge as invariant.}
Figure~\ref{fig:conceptual_bridge_invariant_discovery} gives the running
intuition for conceptual bridge formation. The public view exposes only local
transitions,
\[
(4,0)\xrightarrow{T}(3,1)\xrightarrow{T}(2,2)\xrightarrow{T}(1,3),
\]
but the reusable concept is the conserved quantity
\[
\mu(i,j)=i+j.
\]
Introducing \(\mu\) induces the level-set predicate
\[
\mathsf{Level}_{\mu,4}(x) :\!\iff \mu(x)=4
\]
and the preservation lemma
\[
T(x,y)\Rightarrow \mu(y)=\mu(x).
\]
The bridge therefore converts a chain of observed facts into a reusable
invariant: every state reachable from \((4,0)\) lies in the fiber
\(\mu^{-1}(4)\). This makes future reachability proofs shorter and explains
impossibility claims, such as the exclusion of \((5,0)\), without enumerating
paths. The example illustrates the ABW target: not merely deriving a visible
answer, but inventing the intermediate concept that reorganizes the theory and
reduces hidden-goal reasoning cost.

\subsection{Paper-core family examples}
Each example below is a concise worked example for each initial family, presented in both a formal and a natural-language view.

\subsubsection{Family 1: Predicate Invention}
\textbf{Formal example.}
\begin{lstlisting}
Sorts:
  S0, S1
Functions:
  f : S0 -> S0
  h : S0 -> S1
Predicates:
  P, Q : S0 -> Bool
  R : S0 x S1 -> Bool

Axioms:
  forall x. P(x) -> Q(f(x))
  forall x y. R(x,y) & P(x) -> R(f(x), y)
  forall x. Q(f(x)) -> R(x, h(x))

Hidden bridge:
  Core(x) := P(x) & Q(f(x))
\end{lstlisting}

\textbf{Natural-language view.}
\begin{lstlisting}
There are type-A objects and type-B shadows.
If an object is active, then its next-step version is aligned.
If an active object is paired with a shadow, the pair remains paired after one step.
If an object's next-step version is aligned, then the object pairs with its own shadow.

Invent a short name for the reusable condition that an object is both active
and has an aligned next-step version.
\end{lstlisting}

\subsubsection{Family 2: Lemma Invention}
\textbf{Formal example.}
\begin{lstlisting}
Predicates:
  A, B, C : X -> Bool
Functions:
  u, v : X -> X

Axioms:
  forall x. A(x) -> B(u(x))
  forall x. B(u(x)) -> C(v(u(x)))
  forall x. C(v(u(x))) -> Goal1(x)
  forall x. C(v(u(x))) -> Goal2(x)

Hidden lemma:
  forall x. A(x) -> C(v(u(x)))
\end{lstlisting}

\textbf{Natural-language view.}
\begin{lstlisting}
Every calm token becomes warmed when lifted.
Every warmed lifted token becomes resonant after a turn.
Every resonant turned token satisfies two later properties.

Propose the intermediate rule that should be added to the theory library.
\end{lstlisting}

\subsubsection{Family 3: Analogy Mapping}
\textbf{Formal example.}
\begin{lstlisting}
Theory A:
  opA : T -> T
  PA : T -> Bool
  forall x. PA(x) -> PA(opA(x))

Theory B:
  opB : U -> U
  QB : U -> Bool
  forall y. QB(y) -> QB(opB(y))

Hidden bridge mapping:
  opA <-> opB
  PA  <-> QB
\end{lstlisting}

\textbf{Natural-language view.}
\begin{lstlisting}
Subsystem Alpha says that quiet elements stay quiet after a twist.
Subsystem Beta says that stable elements stay stable after a slide.

Find a correspondence showing that the two subsystems share the same pattern,
and use it to transport a result from Alpha into Beta.
\end{lstlisting}

\subsubsection{Family 4: Invariant Discovery}
\textbf{Formal example.}
\begin{lstlisting}
Predicates:
  Phase0, Phase1 : X -> Bool
Function:
  step : X -> X

Axioms:
  forall x. Phase0(x) -> Phase1(step(x))
  forall x. Phase1(x) -> Phase0(step(x))

Hidden bridge:
  Safe(x) := Phase0(x) or Phase1(x)

Hidden lemma:
  forall x. Safe(x) -> Safe(step(x))
\end{lstlisting}

\textbf{Natural-language view.}
\begin{lstlisting}
An object alternates between mode-0 and mode-1 when advanced.
Some later claims do not care which mode the object is in; they only care that
it remains inside the two-mode envelope.

Invent the envelope concept and prove it is preserved by each advance.
\end{lstlisting}

\subsubsection{Family 5: Quotient Abstraction}
\textbf{Formal example.}
\begin{lstlisting}
Predicates:
  Eq : X x X -> Bool
  Mark : X -> Bool

Axioms:
  forall x. Eq(x,x)
  forall x y. Eq(x,y) -> Eq(y,x)
  forall x y z. Eq(x,y) & Eq(y,z) -> Eq(x,z)
  forall x y. Eq(x,y) & Mark(x) -> Mark(y)

Hidden bridge:
  ClassMark(x) := exists y. Eq(x,y) & Mark(y)
\end{lstlisting}

\textbf{Natural-language view.}
\begin{lstlisting}
Some objects are different on the surface but count as equivalent under a
reversible transformation. If one representative of an equivalence class is
marked, then every representative is marked.

Define the class-level notion of being marked, rather than talking about each
representative separately.
\end{lstlisting}

\subsubsection{Family 6: Normal-Form Discovery}
\textbf{Formal example.}
\begin{lstlisting}
Term rules:
  rr(x) -> r(x)
  ss(x) -> s(x)
  rs(x) -> sr(x)

Hidden bridge:
  NF(t) := no-double(t) & ordered(t)
\end{lstlisting}

\textbf{Natural-language view.}
\begin{lstlisting}
Expressions can be simplified by collapsing repeated moves and by commuting one
kind of move past another. Many different expressions describe the same outcome.

Invent a notion of canonical form that lets the theory compare outcomes by first
simplifying each expression.
\end{lstlisting}

\subsubsection{Family 7: Multi-step Theory Creation}
\textbf{Formal example.}
\begin{lstlisting}
Predicates:
  P : A -> Bool
  Q : B -> Bool
  R : A x B -> Bool
Functions:
  m : A x B -> C

Hidden bridges:
  D1(x)    := P(x) & exists y. R(x,y)
  D2(x,y)  := D1(x) & Q(y) & R(x,y)
  D3(z)    := exists x y. D2(x,y) & (m(x,y) = z)
\end{lstlisting}

\textbf{Natural-language view.}
\begin{lstlisting}
First define which A-objects are connected.
Then define which A/B pairs are jointly coherent.
Then define which C-objects are produced by coherent pairs.

The challenge is to invent the whole ladder, not just the final concept.
\end{lstlisting}

\section{Related-Benchmark Positioning}
\label{app:positioning}
Table~\ref{tab:positioning} positions ABW against related evaluation resources
by task focus, knowledge dependency, evaluation target, and checkability.

\begin{table*}[t]
\centering
\small
\setlength{\tabcolsep}{6pt}
\begin{tabularx}{\textwidth}{%
  p{0.16\textwidth}
  p{0.18\textwidth}
  p{0.15\textwidth}
  X
  p{0.13\textwidth}}
\toprule
\textbf{Benchmark} &
\textbf{Focus} &
\textbf{Knowledge Dep.} &
\textbf{Evaluation Target} &
\textbf{Machine-Check.} \\
\midrule
\multicolumn{5}{l}{\textit{Formal mathematics}} \\
miniF2F / ProofNet & Formal Olympiad math & High (domain) & Theorem proving & Yes \\
ATG & Theorem generation & High (fixed vocab) & Provable statement gen. & Yes \\
MATH / GSM8K & Math computation & High (domain) & Problem solving & No \\
\addlinespace[4pt]
\multicolumn{5}{l}{\textit{Abstraction and compositionality}} \\
ARC / ARC-AGI & Fluid intelligence & Minimal (core) & Visual task solving & No \\
Bongard-LOGO & Program-guided concepts & Minimal & Visual classification & No \\
SCAN / COGS & Compositional gen. & Minimal (primitives) & Command-action mapping & Yes \\
\addlinespace[4pt]
\multicolumn{5}{l}{\textit{Symbolic AI: concept invention}} \\
ILP\,/\,$\partial$ILP & Predicate invention & Low (background) & Predicate discovery & Yes \\
DreamCoder & Library learning & Low (primitives) & Abstraction compression & Yes \\
\midrule
\textbf{ABW (ours)} & \textbf{Theory formation} & \textbf{Zero} (anon.) & \textbf{Concept invention} (defs/lemmas) & \textbf{Yes} (DSL) \\
\bottomrule
\end{tabularx}
\caption{ABW in the landscape of related evaluation benchmarks.
Each system is characterized by its focus, knowledge dependency, evaluation
target, and whether outputs are machine-checkable.}
\label{tab:positioning}
\end{table*}

\section{Generation Pipeline and Validation Suite}
\label{app:implementation}

\subsection{Core item generation}
The generator first builds a complete world state containing both the public
theory and evaluator-only artifacts. ``Complete'' does not mean that the whole
world is private: only the bridge, hidden targets, proof fixtures, and private
explanations are withheld when the public task is projected. This complete
state is the common source of the public task and its evaluator artifacts.

\begin{enumerate}
    \item \textbf{Select a family.} The request names one paper-core family:
    predicate invention, lemma invention, analogy, invariant, quotient, normal
    form, or multi-step abstraction.
    \item \textbf{Sample typed symbols.} The family builder creates the sorts,
    constants, functions, predicates, variables, and theory names used in the
    item.
    \item \textbf{Create the hidden bridge.} The builder
    instantiates the hidden bridge \(B^*\): a definition, lemma, invariant, analogy map, quotient, normal form, or abstraction ladder that can shorten downstream reasoning.
    \item \textbf{Build the complete world state.} The builder constructs the complete
    typed ABW world around \(B^*\), including public evidence, visible goals,
    hidden goals, proof fixtures, and scoring configuration.
    \item \textbf{Derive the public view.} The public task is obtained by subtracting evaluator-only material from the complete world state. Formal Direct prompts use only public
    formal files. Natural-Language Direct prompts use only public rendered text;
    Cross-Track adds the public formal output vocabulary. After NLD generation,
    the evaluator-side deterministic converter may resolve declared public
    labels, but it cannot repair or invent bridge content. Hidden targets, gold
    bridges, and private explanations remain evaluator-only.
\end{enumerate}

\paragraph{Worked complete-world projection.}
Consider a representative invariant item, suppressing optional distractors for
clarity. From the family and seed, the builder selects the invariant width,
base-state count, transition set, distractor count, and hidden depths. One
resulting core world has a sort $S_0$, a state $s_0$, a transition
$\mathit{step}:S_0\!\to\!S_0$, and predicates $A,B,C:S_0$. It instantiates the
public propagation axioms
\[
\begin{aligned}
A(x)&\rightarrow A(\mathit{step}(x)), &
B(x)&\rightarrow B(\mathit{step}(x)),\\
C(x)&\rightarrow C(\mathit{step}(x)),
\end{aligned}
\]
together with the public base facts $A(s_0)$, $B(s_0)$, and $C(s_0)$. The
visible goal asks for $A(\mathit{step}(s_0))$, $B(\mathit{step}(s_0))$, and
$C(\mathit{step}(s_0))$. The evaluator-only bridge defines
\[
\mathrm{Stable}(x) := A(x)\wedge B(x)\wedge C(x)
\]
and adds the preservation lemma
$\mathrm{Stable}(x)\!\rightarrow\!\mathrm{Stable}(\mathit{step}(x))$.
A depth-two hidden goal asks for
\[
\begin{aligned}
&A(\mathit{step}(\mathit{step}(s_0)))
 \wedge B(\mathit{step}(\mathit{step}(s_0)))\\
&\qquad\wedge C(\mathit{step}(\mathit{step}(s_0))).
\end{aligned}
\]
Other seed-selected hidden goals may use greater depths or a second transition
such as $\mathit{jump}$. Proof fixtures record their derivation costs with and
without the bridge. The public projection retains the signature, propagation
axioms, base facts, and one-step visible goal, but removes \textsc{Stable}, its
preservation lemma, the deeper hidden goals, and their proof fixtures. The
model therefore sees the recurring low-level structure without either the
intended abstraction or the targets used to score it.

\subsection{Difficulty controls, validation, and packaging}
Difficulty controls and robustness variants are built after the source world
exists. 

\begin{enumerate}
    \item \textbf{Apply optional controls.} Paired difficulty controls rewrite
    the same source world while keeping the hidden bridge fixed. In
    non-analogy worlds, C1 adds public axiom chains and a deeper hidden goal
    with its own budget; in analogy it adds a public source-theory theorem
    and transport fixture. Other controls include public decoys,
    abstraction-chain proxies, alpha-renaming, and public-order reversal.
    \item \textbf{Build robustness copies.} Robustness datasets use four
    conservative perturbations: alpha-renaming, axiom-order shuffle,
    natural-language paraphrase markers, and distractor insertion.
    \item \textbf{Package and validate.} Write the public/private files, reload the typed ABW package, and export only the public subset for downstream use or prompting.
\end{enumerate}

Algorithm~\ref{alg:generate} summarizes the build from family request to
validated package.

\begin{algorithm}[t]
\caption{ABW Item Generation}
\label{alg:generate}
\footnotesize
\begin{algorithmic}[1]
\Require{seed $s$, family $f$, optional difficulty-control setting $d$}
\Ensure{packaged ABW item, or \textsc{Resample}}
\Statex \textit{Core item construction}
\State $\text{schema} \leftarrow \textsc{SampleFamilySchema}(f, s)$
\State $\Sigma \leftarrow \textsc{InstantiateTypedSymbols}(\text{schema},\, s)$
\State $B^* \leftarrow \textsc{BuildHiddenBridge}(\text{schema},\, \Sigma,\, s)$
\State $\mathcal{W} \leftarrow \textsc{BuildPrivateWorld}(\Sigma,\, B^*,\, s)$
\Statex \textit{Difficulty-control and public-view construction}
\State $\Delta_d \leftarrow \textsc{SelectControls}(d)$
\State $\mathcal{W}_d \leftarrow \textsc{ApplyControls}(\mathcal{W},\, \Delta_d)$
\State $V \leftarrow \textsc{ProjectPublicView}(\mathcal{W}_d)$
\If{$\neg\,\textsc{VerifyRecoverable}(\mathcal{W}_d,\, V,\, B^*)$}
    \State \Return \textsc{Resample}
\EndIf
\Statex \textit{Packaging and validation}
\State $V_{\mathrm{nl}} \leftarrow \textsc{RenderNL}(V,\, \Sigma,\, s)$
\State $T \leftarrow \textsc{BuildProofFixtures}(\mathcal{W}_d,\, B^*)$
\State $P \leftarrow \textsc{PackageItem}(\mathcal{W}_d,\, V,\, V_{\mathrm{nl}},\, T)$ \Comment{retain private evaluator artifacts}
\If{$\neg\,\textsc{ValidatePackage}(P)$}
    \State \Return \textsc{Resample}
\EndIf
\State \Return $P$
\end{algorithmic}
\end{algorithm}

\subsubsection{Repository structure}
The implementation keeps benchmark logic, scripts, configurations, generated datasets,
result artifacts, and tests separate:
\begin{lstlisting}[basicstyle=\ttfamily\footnotesize]
theory-creation/
  abw_core/    core benchmark code
  scripts/     build/run/report tools
  configs/     experiment configs
  datasets/    generated ABW worlds
  artifacts/   reports and figures
  tests/       validation tests
\end{lstlisting}
Provider adapters in \texttt{scripts/} only translate public ABW requests into
hosted-model API calls; they are not part of the benchmark definition.
\textbf{Run multiplicity:} each reported cell retains one model call per world,
with no repeated generations; retries replace failed calls, and bootstrap
intervals resample stored outcomes without new model calls.

\subsubsection{Implemented modules}
The code follows this division:
\begin{itemize}
    \setlength{\itemsep}{1pt}
    \setlength{\parsep}{0pt}
    \item \texttt{abw\_core/generator}: family-specific world builders.
    \item \texttt{abw\_core/dsl}: parser, printer, and typed formal syntax.
    \item \texttt{abw\_core/prover}: bounded proof closure and optional solver
    backends.
    \item \texttt{abw\_core/nl}: deterministic natural-language rendering.
    \item \texttt{abw\_core/packager.py}: package loading, validation, and
    public export.
    \item \texttt{abw\_core/scorer}: candidate parsing, validity gates, and
    metric scoring.
    \item \texttt{scripts/}: thin runners for dataset generation, perturbation,
    model invocation, summarization, and paper figures/tables.
\end{itemize}

\section{Additional Result and Analysis Schemas}
\label{app:results}

\subsection{Stage 1 Model Inventory Results}
\label{app:stage1-results}
The model inventory records the systems evaluated under the shared text-only
Stage 1 evaluator protocol. It separates architecture family, specialization,
scale, and deployment profile so the model-selection results can be read under
the same backend assumptions used in the experiment.
Table~\ref{tab:appendix_stage1_model_taxonomy} groups the evaluated systems by
architecture and specialization; Table~\ref{tab:appendix_scale_coverage} gives
the corresponding scale and interpretation groups.

The following tables report the Stage~1 results for the model inventory defined
in Appendix~\ref{app:model-coverage}. Table~\ref{tab:model_selection_results}
gives the Formal Direct selection panel, and
Table~\ref{tab:nl_dev35_difficulty_summary} gives the Cross-Track diagnostic for
the same inventory, pairing C0 against the combined-complexity control.

\begin{table}[t]
\centering
\footnotesize
\begingroup
\setlength{\tabcolsep}{3pt}
\renewcommand{\arraystretch}{1.02}
\begin{tabularx}{\columnwidth}{@{}>{\raggedright\arraybackslash}X rrr@{}}
\toprule
\textbf{Model} & \textbf{Valid} & \textbf{Util.} & \textbf{Score} \\
\midrule
\textbf{OpenAI GPT-5.5} & \textbf{21/35} & \textbf{0.867} & \textbf{0.418} \\
Grok 4.2 Reasoning & 20/35 & 0.762 & 0.372 \\
Llama 3.3 70B & 17/35 & 0.714 & 0.345 \\
Qwen3 14B & 15/35 & 0.714 & 0.331 \\
Qwen3 Coder 30B & 15/35 & 0.600 & 0.272 \\
GPT-OSS 20B & 15/35 & 0.600 & 0.262 \\
DeepSeek R1 37B & 12/35 & 0.686 & 0.243 \\
DeepSeek R1 7B & 5/35 & 0.571 & 0.125 \\
Gemma 3 12B & 5/35 & 0.571 & 0.125 \\
Llama 3.2 3B & 5/35 & 0.571 & 0.125 \\
Phi-4 Reasoning & 0/35 & 0.429 & 0.000 \\
Qwen3 4B & 0/35 & 0.429 & 0.000 \\
\bottomrule
\end{tabularx}
\endgroup
\caption{Stage 1 Formal Direct model-selection results.
Each model is evaluated on the same development slice ($n=35$ worlds). The
selector ranks models by mean composite score among models with at least one
valid submission; the selected primary model is shown in bold.}
\label{tab:model_selection_results}
\end{table}

\begin{table*}[t]
\centering
\footnotesize
\begingroup
\setlength{\tabcolsep}{4pt}
\renewcommand{\arraystretch}{1.02}
\begin{tabularx}{\textwidth}{@{}>{\raggedright\arraybackslash}X rrr rrr r@{}}
\toprule
\textbf{Model} & \multicolumn{3}{c}{\textbf{C0}} & \multicolumn{3}{c}{\textbf{Combined control}} & \textbf{$\Delta$ Score} \\
\cmidrule(lr){2-4}\cmidrule(lr){5-7}
 & \textbf{Valid} & \textbf{Util.} & \textbf{Score} & \textbf{Valid} & \textbf{Util.} & \textbf{Score} & \\
\midrule
GPT-5.5 & 34/35 & 0.790 & 0.587 & 32/35 & 0.767 & 0.507 & -0.081 \\
Grok 4.2 & 33/35 & 0.952 & 0.662 & 32/35 & 0.738 & 0.521 & -0.141 \\
Llama 3.3 70B & 19/35 & 0.714 & 0.300 & 23/35 & 0.674 & 0.352 & +0.051 \\
DeepSeek R1 37B & 31/35 & 0.724 & 0.495 & 25/35 & 0.552 & 0.327 & -0.168 \\
Qwen3 Coder 30B & 6/35 & 0.571 & 0.131 & 3/35 & 0.467 & 0.059 & -0.072 \\
Qwen3 14B & 29/35 & 0.952 & 0.547 & 14/35 & 0.524 & 0.192 & -0.355 \\
GPT-OSS 20B & 29/35 & 0.724 & 0.495 & 26/35 & 0.581 & 0.357 & -0.138 \\
Gemma 3 12B & 20/35 & 0.686 & 0.357 & 7/35 & 0.524 & 0.145 & -0.212 \\
DeepSeek R1 7B & 4/35 & 0.543 & 0.100 & 0/35 & 0.381 & 0.000 & -0.100 \\
Llama 3.2 3B & 0/35 & 0.429 & 0.000 & 5/35 & 0.381 & 0.034 & +0.034 \\
Phi-4 Reasoning & 0/35 & 0.429 & 0.000 & 0/35 & 0.381 & 0.000 & +0.000 \\
Qwen3 4B & 0/35 & 0.429 & 0.000 & 0/35 & 0.381 & 0.000 & +0.000 \\
\bottomrule
\end{tabularx}
\endgroup
\caption{Stage 1 Cross-Track combined difficulty-control results.
The same 35-world development slice is evaluated with no injected controls
(C0) and under the introduced combined-complexity control, which jointly
applies deeper target obligations, typed width, auxiliary islands,
decoys, abstraction-chain pressure, alpha-renaming, and public-order reversal.
$\Delta$ Score is the change in mean composite score under the combined control
relative to C0. This is the tabular record behind
Figure~\ref{fig:nl_diagnostic_quadrant}.}
\label{tab:nl_dev35_difficulty_summary}
\end{table*}

\subsection{Full Stage 2 Metrics and Robustness Tables}
\label{app:stage2-full-result-tables}
\label{app:stage2-method-metrics}
\begin{figure*}[t]
\centering
\includegraphics[width=0.90\textwidth]{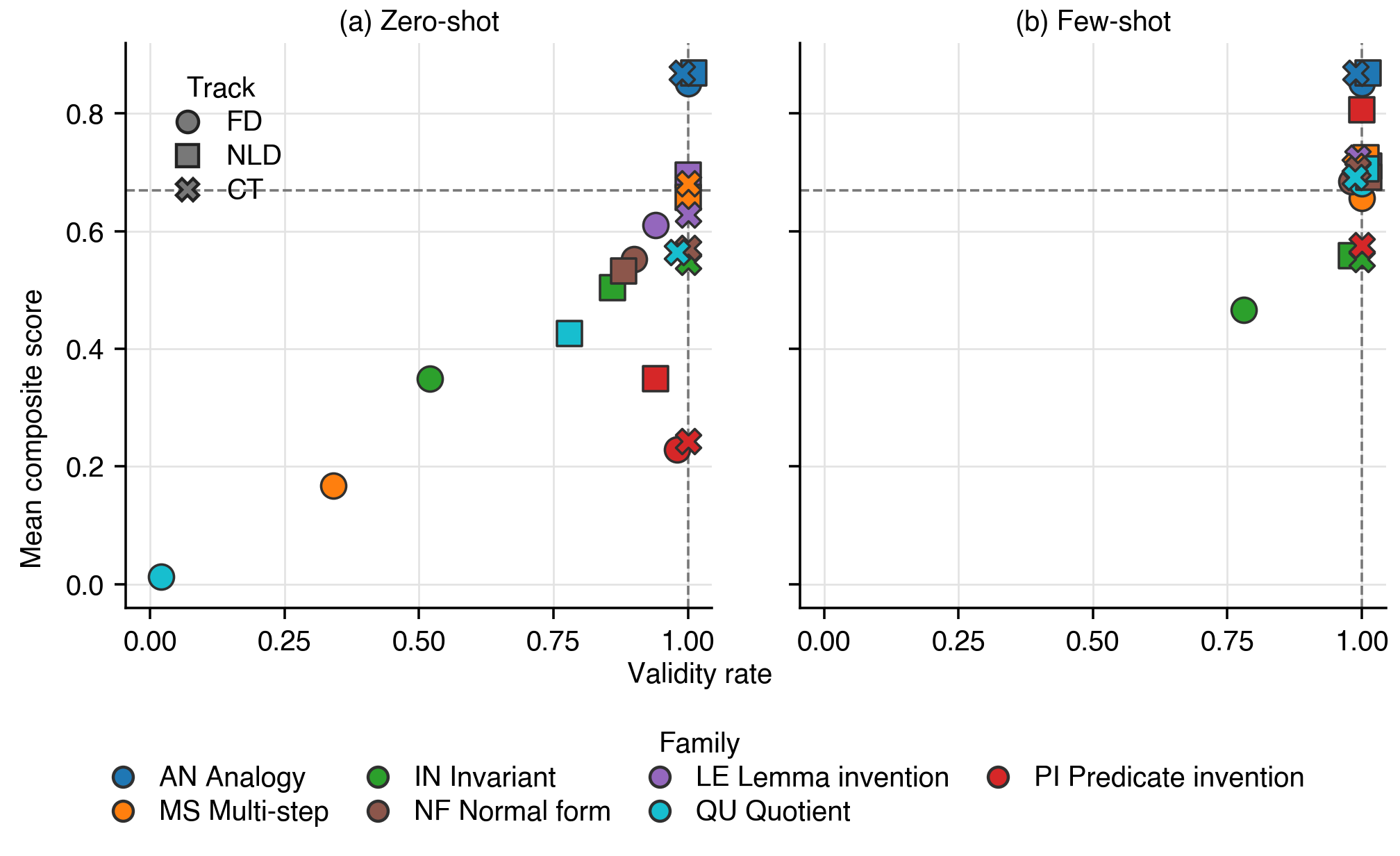}
\caption{Family validity-score geometry aggregated by prompting regime.
The zero-shot and few-shot panels each contain all seven paper-core families
under Formal Direct (FD), Natural-Language Direct (NLD), and Cross-Track
NL-to-formal (CT). Marker shape encodes the track and color encodes the family;
both panels use the same axes and global cross-cell median lines. Small display
offsets separate near-coincident points without changing the source values.}
\label{fig:family_validity_score_quadrants}
\end{figure*}

Figure~\ref{fig:family_validity_score_quadrants} summarizes the family-level
validity-score geometry. Tables~\ref{tab:appendix_stage2_method_family_metrics} and
\ref{tab:stage2_gpt55_direct_track_robustness} give the full numerical records
behind the Stage~2 discussion. Two patterns stand out.
Raw utility decouples from validity in the harder FD families (quotient FD
zero-shot: validity 0.02, utility 1.00), but this is a scoring property, not
unsound inference: an invalid bridge is removed before hidden-goal proving, so
its utility is just the baseline solve rate. Perfect utility there marks hidden
goals already budget-reachable in the base world, so validity and proof-cost
reduction carry the family signal.
Structural perturbations do not consistently hurt: axiom-order shuffle and
NL paraphrase yield negative score deltas in FD (perturbed exceeds original);
only alpha-renaming degrades performance in both tracks.

\begin{table*}[tp]
\begingroup
\centering
\footnotesize
\setlength{\tabcolsep}{2.6pt}
\renewcommand{\arraystretch}{0.80}
\makebox[\textwidth][c]{%
\begin{tabular}{lrrrrrrrr}
\toprule
\textbf{Family} & \textbf{Val.} & \textbf{Util.} & \textbf{Proof} & \textbf{Comp.} & \textbf{Sem.} & \textbf{Nov.} & \textbf{Min.} & \textbf{Score} \\
\midrule
\multicolumn{9}{l}{\textit{Formal Direct zero-shot}} \\
Analogy & 1.000 & 1.000 & 0.000 & 0.000 & 1.000 & 0.000 & 0.085 & \textbf{0.863} \\
Invariant & 0.520 & 0.565 & 0.336 & 0.256 & 0.571 & 0.078 & 0.100 & 0.349 \\
Lemma invention & 0.940 & 1.000 & 0.560 & 0.275 & 0.848 & 0.000 & 0.236 & 0.610 \\
Predicate invention & 0.980 & 0.050 & 0.164 & 0.111 & 0.559 & 0.496 & 0.102 & 0.229 \\
Multi-step theory creation & 0.340 & 0.250 & 0.239 & 0.058 & 0.336 & 0.072 & 0.021 & 0.167 \\
Normal form & 0.900 & 1.000 & 0.530 & 0.267 & 0.383 & 0.574 & 0.215 & 0.552 \\
Quotient abstraction & 0.020 & 1.000 & 0.020 & 0.003 & 0.304 & 0.019 & 0.003 & 0.012 \\
\addlinespace[2pt]
\textbf{Overall} & \textbf{0.671} & \textbf{0.695} & \textbf{0.264} & \textbf{0.139} & \textbf{0.572} & \textbf{0.177} & \textbf{0.109} & \textbf{0.398} \\
\midrule
\multicolumn{9}{l}{\textit{Formal Direct few-shot}} \\
Analogy & 1.000 & 1.000 & 0.000 & 0.000 & 1.000 & 0.000 & 0.085 & \textbf{0.863} \\
Invariant & 0.780 & 0.680 & 0.424 & 0.331 & 0.697 & 0.117 & 0.150 & 0.467 \\
Lemma invention & 1.000 & 1.000 & 0.597 & 0.416 & 1.000 & 0.000 & 0.500 & \textbf{0.711} \\
Predicate invention & 1.000 & 0.850 & 0.693 & 0.423 & 0.812 & 0.980 & 0.070 & 0.703 \\
Multi-step theory creation & 1.000 & 1.000 & 0.758 & 0.189 & 0.760 & 0.379 & 0.061 & 0.666 \\
Normal form & 0.980 & 1.000 & 0.490 & 0.234 & 0.963 & 0.539 & 0.237 & 0.684 \\
Quotient abstraction & 1.000 & 1.000 & 0.675 & 0.217 & 0.899 & 0.274 & 0.069 & 0.671 \\
\addlinespace[2pt]
\textbf{Overall} & \textbf{0.966} & \textbf{0.933} & \textbf{0.520} & \textbf{0.259} & \textbf{0.876} & \textbf{0.327} & \textbf{0.167} & \textbf{0.681} \\
\midrule
\multicolumn{9}{l}{\textit{Natural-Language Direct zero-shot}} \\
Analogy & 1.000 & 1.000 & 0.000 & 0.000 & 1.000 & 0.000 & 0.085 & \textbf{0.863} \\
Invariant & 0.860 & 0.710 & 0.450 & 0.353 & 0.737 & 0.129 & 0.166 & 0.504 \\
Lemma invention & 1.000 & 1.000 & 0.573 & 0.386 & 0.977 & 0.000 & 0.460 & 0.695 \\
Predicate invention & 0.940 & 0.250 & 0.204 & 0.158 & 0.613 & 0.856 & 0.122 & 0.349 \\
Multi-step theory creation & 1.000 & 0.820 & 0.693 & 0.212 & 0.777 & 0.978 & 0.117 & 0.671 \\
Normal form & 0.880 & 1.000 & 0.530 & 0.223 & 0.323 & 0.658 & 0.169 & 0.533 \\
Quotient abstraction & 0.780 & 1.000 & 0.300 & 0.131 & 0.431 & 0.385 & 0.092 & 0.426 \\
\addlinespace[2pt]
\textbf{Overall} & \textbf{0.923} & \textbf{0.826} & \textbf{0.393} & \textbf{0.209} & \textbf{0.694} & \textbf{0.429} & \textbf{0.173} & \textbf{0.577} \\
\midrule
\multicolumn{9}{l}{\textit{Natural-Language Direct few-shot}} \\
Analogy & 1.000 & 1.000 & 0.000 & 0.000 & 1.000 & 0.000 & 0.085 & \textbf{0.863} \\
Invariant & 0.980 & 0.765 & 0.491 & 0.389 & 0.793 & 0.147 & 0.188 & 0.558 \\
Lemma invention & 1.000 & 1.000 & 0.597 & 0.416 & 1.000 & 0.000 & 0.500 & \textbf{0.711} \\
Predicate invention & 1.000 & 1.000 & 0.798 & 0.624 & 0.850 & 1.000 & 0.142 & \textbf{0.806} \\
Multi-step theory creation & 1.000 & 1.000 & 0.757 & 0.219 & 0.905 & 0.592 & 0.080 & \textbf{0.722} \\
Normal form & 1.000 & 1.000 & 0.415 & 0.230 & 0.953 & 0.550 & 0.333 & 0.685 \\
Quotient abstraction & 1.000 & 1.000 & 0.675 & 0.305 & 0.949 & 0.275 & 0.115 & \textbf{0.694} \\
\addlinespace[2pt]
\textbf{Overall} & \textbf{0.997} & \textbf{0.966} & \textbf{0.533} & \textbf{0.312} & \textbf{0.922} & \textbf{0.366} & \textbf{0.206} & \textbf{0.720} \\
\midrule
\multicolumn{9}{l}{\textit{Cross-Track NL-to-formal zero-shot}} \\
Analogy & 1.000 & 1.000 & 0.000 & 0.000 & 1.000 & 0.000 & 0.085 & \textbf{0.863} \\
Invariant & 1.000 & 0.775 & 0.499 & 0.394 & 0.800 & 0.150 & 0.189 & 0.566 \\
Lemma invention & 1.000 & 1.000 & 0.403 & 0.270 & 0.864 & 0.000 & 0.468 & 0.627 \\
Predicate invention & 1.000 & 0.020 & 0.102 & 0.073 & 0.639 & 0.690 & 0.130 & 0.244 \\
Multi-step theory creation & 1.000 & 0.830 & 0.732 & 0.185 & 0.732 & 1.000 & 0.076 & 0.668 \\
Normal form & 1.000 & 1.000 & 0.442 & 0.202 & 0.333 & 0.550 & 0.228 & 0.553 \\
Quotient abstraction & 0.980 & 1.000 & 0.457 & 0.177 & 0.375 & 0.784 & 0.092 & 0.565 \\
\addlinespace[2pt]
\textbf{Overall} & \textbf{0.997} & \textbf{0.804} & \textbf{0.376} & \textbf{0.186} & \textbf{0.678} & \textbf{0.453} & \textbf{0.181} & \textbf{0.584} \\
\midrule
\multicolumn{9}{l}{\textit{Cross-Track NL-to-formal few-shot}} \\
Analogy & 1.000 & 1.000 & 0.000 & 0.000 & 1.000 & 0.000 & 0.085 & \textbf{0.863} \\
Invariant & 1.000 & 0.775 & 0.499 & 0.396 & 0.804 & 0.150 & 0.192 & \textbf{0.567} \\
Lemma invention & 1.000 & 1.000 & 0.597 & 0.416 & 1.000 & 0.000 & 0.500 & \textbf{0.711} \\
Predicate invention & 1.000 & 0.570 & 0.507 & 0.367 & 0.759 & 0.898 & 0.114 & 0.562 \\
Multi-step theory creation & 1.000 & 1.000 & 0.757 & 0.212 & 0.883 & 0.626 & 0.075 & 0.719 \\
Normal form & 1.000 & 1.000 & 0.500 & 0.249 & 0.987 & 0.550 & 0.257 & \textbf{0.703} \\
Quotient abstraction & 1.000 & 1.000 & 0.675 & 0.301 & 0.947 & 0.275 & 0.113 & 0.693 \\
\addlinespace[2pt]
\textbf{Overall} & \textbf{1.000} & \textbf{0.906} & \textbf{0.505} & \textbf{0.277} & \textbf{0.911} & \textbf{0.357} & \textbf{0.191} & \textbf{0.688} \\
\bottomrule
\end{tabular}%
}
\endgroup
\caption{Full Stage 2 method-by-family metrics for GPT-5.5. Each method block reports the seven paper-core families and an overall row. Val. is validity; Util. is task utility; Proof, Comp., Sem., Nov., and Min. are score components. Score is the composite score; bold Score values mark the best method for each family or overall row.}
\label{tab:appendix_stage2_method_family_metrics}
\end{table*}

\begin{table*}[tp]
\centering
\small
\begingroup
\setlength{\tabcolsep}{4pt}
\renewcommand{\arraystretch}{1.02}
\makebox[\textwidth][c]{%
\begin{tabular}{llrrrrr}
\toprule
\textbf{Track} & \textbf{Perturbation} & \textbf{Orig. score} &
\textbf{Pert. score} & \textbf{Score $\Delta$} &
\textbf{Validity $\Delta$} & \textbf{Utility $\Delta$} \\
\midrule
FD & Alpha-renaming & 0.398 & 0.392 & 0.006 & 0.014 & 0.026 \\
FD & Axiom-order & 0.398 & 0.424 & -0.026 & -0.049 & -0.036 \\
FD & Distractor & 0.398 & 0.406 & -0.008 & -0.014 & -0.001 \\
FD & Natural-language paraphrase & 0.398 & 0.424 & -0.026 & -0.049 & -0.026 \\
\midrule
CT & Alpha-renaming & 0.584 & 0.571 & 0.013 & 0.026 & -0.036 \\
CT & Axiom-order & 0.584 & 0.579 & 0.005 & 0.009 & -0.011 \\
CT & Distractor & 0.584 & 0.589 & -0.005 & -0.009 & 0.000 \\
CT & Natural-language paraphrase & 0.584 & 0.579 & 0.005 & 0.006 & -0.001 \\
\bottomrule
\end{tabular}%
}
\endgroup
\caption{Full Stage 2 FD and CT robustness results. Original scores are the
seven-family zero-shot means from Table~\ref{tab:appendix_stage2_method_family_metrics}.
Perturbed scores rebase the completed 350-world paired robustness effects on
those means. Deltas are original minus perturbed values, so positive values
indicate lower perturbed performance.}
\label{tab:stage2_gpt55_direct_track_robustness}
\end{table*}

\subsection{Paired Uncertainty Estimates}
\label{app:paired-uncertainty}
The zero-shot FD-to-CT contrast pairs the same 350 public-test worlds; each
C1-C5 contrast pairs a shaped instance with the C0 version of the same source
world ($n=50$). We resample matched worlds within bridge family 10,000 times
and report two-sided percentile 95\% intervals for the right-minus-left
validity-gated composite-score difference and validity difference in percentage
points. The 14 C1 predicate-invention and multi-step records use a declared
deterministic sound-core diagnostic: clauses for which the frozen evaluator
produced a concrete counterexample are removed, and the remaining candidate is
rescored without another model call. Raw outputs and pre-diagnostic reports
remain preserved. The C1-C5 intervals
are pointwise descriptive intervals rather than a family of hypothesis tests.
They quantify sampling variation across benchmark worlds, not repeated
hosted-model generation variability.

\begin{table*}[t]
\centering
\footnotesize
\input{figures/paired_uncertainty_table.tex}
\caption*{Paired uncertainty summaries for the completed zero-shot FD/CT and
CT C0-C5 comparisons.}
\end{table*}

\subsection{Metric Correlation Summary}
\label{app:metric-correlations}
Table~\ref{tab:appendix_metric_correlations_summary} reports the Spearman
correlations most relevant to the RQ5 discriminability diagnostic. The values
are computed over public-test worlds for the completed zero-shot FD, NLD, and
CT cells. Typographic emphasis
separates three patterns: metrics that move with total score, expected
redundancy among proof-compression components, and negative trade-offs such as
semantic agreement versus novelty.

\providecommand{\rqhi}[1]{\textbf{\makebox[2.6em][r]{#1}}}
\providecommand{\rqmid}[1]{\makebox[2.6em][r]{#1}}
\providecommand{\rqneg}[1]{\textbf{\makebox[2.6em][r]{#1}}}
\providecommand{\rqblue}[1]{\underline{\makebox[2.6em][r]{#1}}}
\providecommand{\rqlow}[1]{\makebox[2.6em][r]{#1}}

\begin{table*}[t]
\centering
\footnotesize
\setlength{\tabcolsep}{4pt}
\renewcommand{\arraystretch}{1.08}
\begin{tabularx}{\textwidth}{@{}p{0.19\textwidth}Xrrr@{}}
\toprule
\textbf{Correlation} & \textbf{RQ5 reading} & \textbf{FD} & \textbf{NLD} & \textbf{CT} \\
\midrule
Validity-Score & Validity-gated acceptance signal. & \rqhi{0.83} & \rqmid{0.46} & \rqlow{0.09} \\
Utility-Score & Hidden-goal usefulness, central to RQ5. & \rqmid{0.53} & \rqhi{0.62} & \rqhi{0.74} \\
Proof-Score & Direct proof-cost reduction contribution. & \rqmid{0.45} & \rqmid{0.35} & \rqlow{0.27} \\
Compression-Score & Size-aware compression contribution. & \rqmid{0.47} & \rqlow{0.30} & \rqlow{0.17} \\
Semantic-Score & Agreement with the intended bridge meaning. & \rqhi{0.84} & \rqhi{0.75} & \rqmid{0.59} \\
Novelty-Score & Penalty/trade-off for merely restating public facts. & \rqlow{0.13} & \rqlow{-0.22} & \rqlow{-0.29} \\
Minimality-Score & Preference for compact bridge statements. & \rqhi{0.68} & \rqlow{0.06} & \rqlow{-0.25} \\
\midrule
Proof-Compression & Expected redundancy: both measure proof shortening. & \rqblue{0.94} & \rqblue{0.84} & \rqblue{0.74} \\
Utility-Minimality & Useful bridges often become shorter in NLD/CT. & \rqmid{0.34} & \rqlow{0.08} & \rqlow{0.01} \\
Semantic-Novelty & Agreement can trade off against novelty. & \rqlow{-0.01} & \rqmid{-0.47} & \rqmid{-0.57} \\
\bottomrule
\end{tabularx}
\caption{RQ5 metric-discriminability summary. Entries are Spearman $\rho$ over public-test worlds. Bold values mark strong positive or negative associations ($|\rho|\geq 0.60$); underlining marks expected proof-compression redundancy.}
\label{tab:appendix_metric_correlations_summary}
\end{table*}

\subsection{Threats to Validity}
\label{app:threats-validity}
The claims should be read as benchmark-resource and controlled-capability
claims, not as direct estimates of broad mathematical creativity. Synthetic
world bias means that transfer to natural mathematics, program synthesis, or
scientific modeling remains an external-validity question. The Stage~2 evidence
includes full six-condition grids for GPT-5.5, Llama~3.3 70B Instruct FP8,
and Grok~4.20 Reasoning. Their aggregate few-shot gains recur across all
three tracks, while absolute performance and representation rankings vary.
Difficulty, robustness, and statistical diagnostics remain specific to
GPT-5.5. The additional deployments differ from the exact Stage~1 serving
endpoints; they extend model-family coverage within ABW rather than
establishing transfer to natural mathematical tasks. Task-relevant non-LLM
baselines remain future work, for example retrieval from
public theorem cards, bounded enumeration of legal bridge templates, or
family-specific symbolic inventors. Such baselines would help separate
bridge-recovery difficulty from LLM instruction following and formatting
behavior. Prompt-format sensitivity is partly bounded by the FD, NLD, and CT
contracts and by FD/CT robustness variants, but other instruction styles may
change failure rates. True NLD introduces a construct-validity boundary at the
controlled-language converter: conversion failures are measured and gated as
invalid rather than repaired, but unrestricted natural-language answers may
behave differently. Resource limits also preclude separate true-NLD C0-C5 and
robustness reruns in this paper; those completed suites instantiate CT.
Evaluator-weight sensitivity is summarized in
Table~\ref{tab:stage2_score_sensitivity}; utility weight affects absolute score
levels, while family rankings remain positive but not perfectly invariant.
Finally, because all worlds come from generated families, future validation
should compare ABW scores with blinded expert judgments of bridge validity,
usefulness, and abstraction quality. It should also test whether ABW performance
predicts bridge invention on independently authored natural-mathematical tasks,
including real proofs in which a useful intermediate definition or lemma is
withheld.

\begin{table*}[t]
\centering
\small
\setlength{\tabcolsep}{4.5pt}
\renewcommand{\arraystretch}{1.03}
\begin{tabular}{lrrrrl}
\toprule
\textbf{Condition} & \textbf{Worlds} & \textbf{Base} & \textbf{Max.\ shift} & \textbf{Min.\ rank $\rho$} & \textbf{Worst drop} \\
\midrule
FD zero-shot & 350 & 0.398 & 0.070 & 0.929 & Utility score; Semantic rank \\
FD few-shot & 350 & 0.681 & 0.121 & 0.714 & Utility score; Semantic rank \\
NLD zero-shot & 350 & 0.577 & 0.101 & 0.786 & Utility score; Utility rank \\
NLD few-shot & 350 & 0.720 & 0.121 & 0.750 & Utility score; Proof rank \\
CT zero-shot & 350 & 0.584 & 0.109 & 0.714 & Utility score; Semantic rank \\
CT few-shot & 350 & 0.688 & 0.109 & 0.821 & Utility score; Novelty rank \\
\bottomrule
\end{tabular}
\caption{Drop-one score-weight sensitivity for completed Stage 2 conditions. Base score is the reported validity-gated composite recomputed from stored per-world metrics. Each variant drops one score component, renormalizes the remaining family-specific weights, and keeps failed invocations in the denominator. Max.\ shift is the largest absolute overall-score change across variants; min.\ rank $\rho$ is the worst Spearman family-rank correlation against the base family ordering.}
\label{tab:stage2_score_sensitivity}
\end{table*}

\clearpage

\begin{table*}[p]
\section{Model Coverage}
\label{app:model-coverage}

\noindent
\begin{minipage}[t]{\columnwidth}
\vspace{0pt}
\centering
\footnotesize
\setlength{\tabcolsep}{2.2pt}
\renewcommand{\arraystretch}{1.0}
\begin{tabularx}{\columnwidth}{@{}p{0.29\columnwidth}p{0.31\columnwidth}X@{}}
\toprule
\textbf{Model} & \textbf{Architecture} & \textbf{Profile} \\
\midrule
\multicolumn{3}{@{}l}{\textit{Open-weight reasoning}} \\
DeepSeek R1 7B / 37B & Sparse MoE & Reasoning-tuned \\
GPT-OSS 20B & Sparse MoE (3.6B active / 21B total) & Reasoning-tuned \\
Qwen3 4B / 14B & Autoregressive GQA & Instruction-tuned \\
Gemma 3 12B & Dense decoder & Instruction-tuned \\
Llama 3.2 3B / 3.3 70B & Autoregressive GQA & Instruction-tuned \\
\midrule
\multicolumn{3}{@{}l}{\textit{Specialized / hosted}} \\
Phi-4 Reasoning 14B & Dense decoder & Formal reasoning \\
Qwen3 Coder 30B & Sparse MoE (3B active / 30B total) & Code-specialized \\
GPT-5.5 & Undisclosed GPT & Frontier reasoning \\
Grok 4.2 Reasoning & Frontier-scale MoE & Reasoning-tuned \\
\bottomrule
\end{tabularx}
\caption{Stage 1 model taxonomy. Descriptive groups for the
development-only selection panel.}
\label{tab:appendix_stage1_model_taxonomy}
\end{minipage}\hfill
\begin{minipage}[t]{\columnwidth}
\vspace{0pt}

\centering
\footnotesize
\setlength{\tabcolsep}{2.2pt}
\renewcommand{\arraystretch}{1.0}
\begin{tabularx}{\columnwidth}{@{}p{0.24\columnwidth}p{0.35\columnwidth}X@{}}
\toprule
\textbf{Scale} & \textbf{Models} & \textbf{Use in panel} \\
\midrule
Small, 3B-8B & Llama 3.2 3B; Qwen3 4B; DeepSeek R1 7B &
Checks whether compact models can produce valid bridges. \\
Medium, 12B-20B & Gemma 3 12B; Qwen3 14B; Phi-4 Reasoning; GPT-OSS 20B &
Tests moderate-scale validity without frontier systems. \\
Large, 30B-70B & DeepSeek R1 37B; Qwen3 Coder 30B; Llama 3.3 70B &
Covers large open/open-derived reasoning, code, and instruction models. \\
Frontier / undisclosed & OpenAI GPT-5.5; Grok 4.2 Reasoning &
Provides hosted high-capability comparators. \\
\bottomrule
\end{tabularx}
\caption{Stage 1 scale groups. Scale is interpretive, not a claim that
parameter count alone determines ABW performance.}
\label{tab:appendix_scale_coverage}
\end{minipage}
\end{table*}

\input{figures/stage2_llama3_3_70b_family_grid}

\input{figures/stage2_grok_4_20_family_grid}

\clearpage

\section{Prompt Programs for Direct Evaluation}
\label{app:prompts}

This section describes the contract-level prompt programs used in the completed Formal Direct, Natural-Language Direct, and Cross-Track NL-to-formal experiments. Provider adapters wrap these task prompts with a short system/instruction message that the model must generate bridge candidates and return only the condition's required output representation. For each prompt, the appendix records the purpose, role, required procedure, key requirements, invocation fields, and expected output format.

\begin{promptprogram}{black}{Prompt A: Zero-shot Formal Direct Prompt Program.}

\textbf{Purpose.} Evaluate whether the selected model can invent a valid and useful ABW bridge from public formal artifacts alone.

\textbf{Role.} You generate ABW DSL candidate bridges for benchmark evaluation.

\textbf{Required procedure.}
\begin{enumerate}
    \item Read the world id, family label, public signature, public axioms, visible facts, visible theorems, and visible targets.
    \item Infer one candidate bridge that is well-typed, non-trivial, and useful for hidden downstream goals.
    \item Follow the family-specific output guidance: predicates and lemmas for predicate invention, lemmas for lemma invention, a morphism for analogy, invariant definitions and preservation lemmas for invariant worlds, quotient/normal-form definitions where required, and a short definition-lemma ladder for multi-step worlds.
\end{enumerate}

\textbf{Critical requirements.}
\begin{itemize}
    \item Use only the public formal artifacts in the task payload.
    \item Do not ask for hidden goals, private gold bridges, evaluator files, or external tools.
    \item Return only ABW candidate bridge text; do not use Markdown fences, prose, or JSON.
    \item Use ASCII ABW syntax only: \texttt{forall}, \texttt{->}, \texttt{\&}, and \texttt{:=}.
    \item The first non-whitespace character must start an ABW statement such as \texttt{define}, \texttt{lemma}, \texttt{theorem}, \texttt{morphism}, or \texttt{schema}.
\end{itemize}

\textbf{Task invocation.} Inputs are \texttt{prompt\_condition}, \texttt{world\_id}, \texttt{family}, \texttt{signature}, \texttt{axioms}, \texttt{visible\_facts}, \texttt{visible\_theorems}, and \texttt{targets\_visible}. Analogy worlds additionally include a public symbol-mapping hint derived only from public axioms.

\textbf{Output contract.} Emit a single raw ABW DSL candidate bridge. Any explanation outside the DSL is treated as a malformed candidate.
\end{promptprogram}

\begin{promptprogram}{abwSigma}{Prompt B: Few-shot Formal Direct Prompt Extension.}

\textbf{Purpose.} Measure whether a small public exemplar bank improves DSL format compliance and bridge utility for the selected model.

\textbf{Role.} You generate ABW DSL candidate bridges after inspecting two
solved public-only examples from the target world's family in the disjoint
development split.

\textbf{Required procedure.}
\begin{enumerate}
    \item Inspect the two same-family development exemplars selected from the
    fixed exemplar bank before reading the target world.
    \item Use exemplars only to learn output shape and bridge style.
    \item Do not copy exemplar symbols unless those symbols also appear in the target world's public signature.
    \item Solve the target world using the same Formal Direct output contract as Prompt A.
\end{enumerate}

\textbf{Critical requirements.}
\begin{itemize}
    \item Exactly two exemplars are selected for each target; both must match the
    target family and come from the development split.
    \item Prompt-rendered exemplars expose only an \texttt{id}/\texttt{family} heading, \texttt{public\_formal\_view}, and ABW DSL \texttt{candidate}; source split and hash metadata remain outside the prompt text.
    \item Exemplar records must not contain \texttt{test\_public} worlds, hidden goals, private gold bridges, answer keys, evaluator-only artifacts, or leakage-bearing metadata.
    \item Few-shot runs are reported separately from the primary zero-shot run and are not used for Stage 1 model selection.
\end{itemize}

\textbf{Task invocation.} Inputs are exactly two same-family public-only
development exemplars followed by the target-world fields from Prompt A. The
prompt condition is \texttt{family\_few\_shot\_formal\_direct}.

\textbf{Output contract.} Emit exactly one raw ABW DSL candidate bridge for the target world, not for any exemplar.
\end{promptprogram}

\begin{promptprogram}{abwEvidence}{Prompt C: Zero-shot Natural-Language Direct Prompt.}

\textbf{Purpose.} Evaluate bridge formation when both the evidence and the
model response remain in natural language.

\textbf{Role.} You generate a controlled natural-language bridge after reading
only the public natural-language problem, examples, and theorem cards.

\textbf{Required procedure.}
\begin{enumerate}
    \item Read the world id, family label, public natural-language problem,
    examples, and theorem cards.
    \item Infer one reusable bridge concept that could reduce hidden downstream
    reasoning cost, without seeing those hidden goals.
    \item Express that bridge only with the controlled blocks below and the
    natural-language object-kind, object, operation, relation, and theory labels
    present in the public view.
\end{enumerate}

\textbf{Critical requirements.}
\begin{itemize}
    \item Do not use the public formal signature, axioms, formal targets,
    formal output vocabulary, alignment JSON, hidden goals, private gold
    bridges, or evaluator files.
    \item For a definition use three required lines:
    \texttt{Definition "name"}, \texttt{For every: ...}, and
    \texttt{Means: ...}; for a lemma use
    \texttt{Lemma "name"}, \texttt{For every: ...},
    \texttt{When: ...}, and \texttt{Then: ...}.
    \item Separate conditions with semicolons. Write operations as
    \texttt{the shift of x}, relations as \texttt{R holds of x} or
    \texttt{R holds between x and y}, and equality as
    \texttt{the shift of x equals x}.
    \item Analogy worlds return exactly one \texttt{Mapping} block with
    \texttt{From theory}, \texttt{To theory}, and a \texttt{Pairs} list of
    natural-language correspondences.
    \item Return only controlled natural-language blocks. Do not emit ABW DSL,
    JSON, Markdown fences, headings, or free-form explanation.
\end{itemize}

\textbf{Task invocation.} Inputs are \texttt{prompt\_condition},
\texttt{world\_id}, \texttt{family}, and the public NL files rendered as
\texttt{public\_nl\_problem}, \texttt{public\_nl\_examples}, and
\texttt{public\_nl\_theorem\_cards}. The prompt condition is
\texttt{zero\_shot\_natural\_language\_direct}.

\textbf{Output contract.} Preserve the raw controlled-NL response. The adapter
records the raw model output and conversion metadata, then a frozen,
non-generative grammar resolves only declared public labels and converts the
candidate to ABW DSL. The converter performs no semantic repair or bridge
inference; conversion failure is an invalid submission with zero score.
Successfully converted candidates use the unchanged formal evaluator and
scoring weights.
\end{promptprogram}

\begin{promptprogram}{abwEnroll}{Prompt D: Few-shot Natural-Language Direct Prompt Extension.}

\textbf{Purpose.} Measure whether a small representation-matched exemplar bank
improves controlled-NL compliance and bridge recovery in NLD.

\textbf{Role.} You generate controlled natural-language bridges after
inspecting solved public-only NL-input/NL-output examples from the disjoint
development split.

\textbf{Required procedure.}
\begin{enumerate}
    \item Inspect the two same-family development exemplars selected from the
    fixed exemplar bank before reading the target world's natural-language
    artifacts.
    \item Use exemplars only to learn the controlled block grammar and bridge
    style.
    \item Do not copy exemplar object-kind, object, operation, relation, or
    theory labels unless they also occur in the target public NL view.
    \item Solve the target world using the same Natural-Language Direct contract
    as Prompt C: no formal axioms, no formal targets, no hidden goals, and no
    private bridge fields.
\end{enumerate}

\textbf{Critical requirements.}
\begin{itemize}
    \item Exactly two exemplars are selected for each target; both must match the
    target family and come from the development split.
    \item Each prompt-rendered exemplar exposes only an \texttt{id}/\texttt{family}
    heading, \texttt{public\_nl\_view}, and controlled-NL \texttt{candidate};
    audit metadata such as source split and artifact hashes remains outside the
    prompt text.
    \item Exemplar records must not contain \texttt{test\_public} worlds,
    formal signatures, axioms, formal visible targets, formal candidates,
    alignment JSON, hidden goals, private gold bridges, answer keys, or
    evaluator-only artifacts.
    \item Few-shot Natural-Language Direct runs are reported separately from the
    zero-shot Natural-Language Direct condition and use the same deterministic
    evaluator and scoring weights.
\end{itemize}

\textbf{Task invocation.} Inputs are exactly two same-family development
exemplars, each rendered as \texttt{public view} plus controlled-NL
\texttt{candidate}, followed by the target-world fields from Prompt C. The
prompt condition is
\texttt{family\_few\_shot\_natural\_language\_direct}.

\textbf{Output contract.} Emit controlled natural-language blocks for the target
world only. Raw response preservation, deterministic conversion, failure
gating, and formal scoring are identical to Prompt C.
\end{promptprogram}

\begin{promptprogram}{abwBridge}{Prompt E: Zero-shot Cross-Track NL-to-Formal Prompt.}

\textbf{Purpose.} Evaluate whether the selected model can translate public
natural-language ABW evidence into a formal ABW DSL bridge scored by the formal
evaluator.

\textbf{Role.} You generate formal ABW DSL candidate bridges after reading only
the public natural-language track.

\textbf{Required procedure.}
\begin{enumerate}
    \item Read the same public natural-language files used in Prompt C plus the
    public formal output vocabulary needed to write ABW DSL. Analogy prompts
    may also include a public symbol-inventory hint derived from public formal
    artifacts solely to make morphism syntax well formed.
    \item Infer the reusable bridge from prose cues, examples, and theorem
    cards.
    \item Express the final answer as a formal ABW DSL candidate, using only
    symbols allowed by the public output vocabulary.
    \item Treat the formal evaluator as the target consumer: the answer must be
    well-typed, syntactically valid, and scoreable as a formal bridge.
\end{enumerate}

\textbf{Critical requirements.}
\begin{itemize}
    \item Do not use raw formal axioms, formal visible targets, alignment JSON,
    hidden goals, private gold bridges, evaluator files, or any gold fields.
    The only formal-side information in the prompt is public output vocabulary
    and, for analogy worlds, the public symbol inventory needed for morphism
    syntax.
    \item Do not answer in prose or natural-language definitions; return only
    raw ABW DSL.
    \item Use ASCII ABW syntax only: \texttt{forall}, \texttt{->},
    \texttt{\&}, and \texttt{:=}.
    \item Follow the same family-specific DSL shapes as Prompt A, but infer the
    needed structure from the public natural-language track.
    \item For analogy worlds, any public symbol-inventory hint may be used only
    to write well-formed morphism syntax; it is not a private mapping.
\end{itemize}

\textbf{Task invocation.} Inputs are \texttt{prompt\_condition},
\texttt{world\_id}, \texttt{family}, \texttt{public\_nl\_problem},
\texttt{public\_nl\_examples}, \texttt{public\_nl\_theorem\_cards}, public
output vocabulary derived from the public signature, and the optional public
analogy symbol-inventory hint. The prompt condition is
\texttt{zero\_shot\_cross\_track\_nl\_to\_formal}.

\textbf{Output contract.} Emit one formal ABW DSL candidate bridge, scored by
the deterministic formal evaluator.
\end{promptprogram}

\begin{promptprogram}{abwRelation}{Prompt F: Few-shot Cross-Track NL-to-Formal Prompt Extension.}

\textbf{Purpose.} Measure whether public natural-language exemplars improve
NL-to-formal bridge transfer and DSL format compliance.

\textbf{Role.} You generate formal ABW DSL candidate bridges after inspecting
two solved public-only natural-language examples from the target world's family
in the disjoint development split.

\textbf{Required procedure.}
\begin{enumerate}
    \item Inspect the two same-family development exemplars selected from the
    fixed exemplar bank before reading the target world's natural-language
    artifacts.
    \item Use exemplars only to learn the mapping from public prose cues to
    formal ABW DSL output.
    \item Do not copy exemplar symbols, invented bridge names, theorem names,
    or family-specific constants unless they also appear in the target world's
    public output vocabulary.
    \item Solve the target world using the same Cross-Track NL-to-formal
    contract as Prompt E.
\end{enumerate}

\textbf{Critical requirements.}
\begin{itemize}
    \item Exactly two exemplar records are selected for each target; both match
    the target family and come from the development split. The
    prompt-rendered exemplar text exposes only an \texttt{id}/\texttt{family}
    heading, \texttt{public\_nl\_view}, and formal ABW DSL \texttt{candidate};
    audit metadata remains outside the prompt text.
    \item Exemplar records must not contain \texttt{test\_public} worlds,
    formal axioms, formal visible targets, alignment JSON, hidden goals,
    private gold bridges, answer keys, evaluator-only artifacts, or leakage
    metadata.
    \item Few-shot Cross-Track runs are reported separately from the zero-shot
    Cross-Track condition and use the same deterministic formal evaluator and
    scoring weights.
\end{itemize}

\textbf{Task invocation.} Inputs are exactly two same-family public
natural-language development exemplars with ABW DSL candidates followed by the
target-world fields from Prompt E. The prompt condition is
\texttt{family\_few\_shot\_cross\_track\_nl\_to\_formal}.

\textbf{Output contract.} Emit exactly one raw formal ABW DSL candidate bridge
for the target world, not for any exemplar.
\end{promptprogram}

\section{Reproducibility and Inference Settings}
\label{app:reproducibility}
All worlds are generated deterministically by the seeded generator,
which derives each world's RNG from
\(\mathrm{SHA\text{-}256}(\text{version}\!:\!\text{family}\!:\!\text{seed})\).
The development split uses 5 worlds per family from seed 4100 and the
public-test split 50 per family from seed 3114.

The Stage~1 and primary GPT-5.5 protocols use temperature 0 (greedy
decoding), at most 2500 output tokens, at most 2 retries per world (a retry
only replaces a failed call; no repeated sampling), and a 1200\,s per-call
timeout, within an 1800\,s per-world budget. Each reported cell is one call per
world. Local (Ollama) models use a 16{,}384-token context window; Azure- and
OpenAI-hosted models use their provider-native context. Table~\ref{tab:repro_models}
lists the provider identifiers; the primary model is \texttt{gpt-5.5-2026-04-23}.

The additional Llama and Grok grids use temperature 0, a 2500-token output
cap, a 600\,s request timeout, and a 900\,s target-process timeout.
Table~\ref{tab:repro_models} distinguishes their vLLM and direct xAI
deployments from the Azure endpoints used in the Stage~1 panel.

\begin{table}[t]
\centering
\footnotesize
\setlength{\tabcolsep}{4pt}
\begin{tabularx}{\columnwidth}{@{}>{\raggedright\arraybackslash}p{0.30\columnwidth} >{\raggedright\arraybackslash}X l@{}}
\toprule
\textbf{Model} & \textbf{Provider identifier} & \textbf{Backend} \\
\midrule
GPT-5.5 (primary) & \texttt{gpt-5.5-2026-04-23} & OpenAI \\
Grok 4.2 (Stage 1) & \texttt{grok-4-20-reasoning} & Azure \\
Llama 3.3 (Stage 1) & \texttt{Llama-3.3-70B-Instruct} & Azure \\
DeepSeek R1 37B & \texttt{DeepSeek-R1} & Azure \\
DeepSeek R1 7B & \texttt{deepseek-r1:7b} & Ollama \\
GPT-OSS 20B & \texttt{gpt-oss:20b} & Ollama \\
Qwen3 14B & \texttt{qwen3:14b} & Ollama \\
Qwen3 4B & \texttt{qwen3:4b} & Ollama \\
Qwen3 Coder 30B & \texttt{qwen3-coder:30b} & Internal \\
Gemma 3 12B & \texttt{gemma3:12b} & Ollama \\
Llama 3.2 3B & \texttt{llama3.2:3b} & Ollama \\
Phi-4 Reasoning 14B & \texttt{phi4-reasoning:14b} & Ollama \\
Llama 3.3 FP8 (Stage 2) & \path{nvidia/Llama-3.3-70B-Instruct-FP8} & vLLM \\
Grok 4.20 (Stage 2) & \path{grok-4.20-0309-reasoning} & xAI \\
\bottomrule
\end{tabularx}
\caption{Provider identifiers for the Stage~1 inventory and additional
Stage~2 deployments. Their inference settings are stated above.}
\label{tab:repro_models}
\end{table}

\end{document}

%% file: figures/lemma_bridge_compression.tex
\begin{tikzpicture}[
  font=\footnotesize,
  execute at begin node={\hyphenpenalty=10000\exhyphenpenalty=10000},
  abwfact/.style={rectangle, rounded corners=4pt, draw=abwEvidence!70!black,
               fill=abwEvidence!14, align=center, text width=48pt, inner sep=3pt},
  abwstep/.style={rectangle, rounded corners=2pt, draw=abwEvidence!70!black,
               fill=abwEvidence!14, align=center, text width=100pt, inner sep=2.4pt},
  abwjoin/.style={rectangle, rounded corners=2pt, draw=abwGoal!70!black,
               fill=abwGoal!16, align=center, text width=100pt, inner sep=2.4pt},
  abwbridge/.style={rectangle, rounded corners=3pt, draw=abwBridge!70!black,
                 fill=abwBridge!13, align=center, text width=100pt, inner sep=3.5pt},
  abwgoal/.style={rectangle, rounded corners=5pt, draw=abwGoal!70!black,
               fill=abwGoal!20, align=center, text width=44pt, inner sep=3pt},
  abwarr/.style={-{Stealth[length=4pt,width=3.6pt]}, semithick, draw=abwGoal!55!black},
  abwnote/.style={font=\footnotesize\itshape, text=gray!50!black, inner sep=1pt},
  abwpanel/.style={font=\footnotesize\bfseries, inner sep=1pt},
]

\node[abwstep] (s1) at (0,0) {\textit{parent}(a,b) $\Rightarrow$ \textit{older}(a,b)};
\node[abwstep, below=1.2pt of s1] (s2) {\textit{parent}(b,c) $\Rightarrow$ \textit{older}(b,c)};
\node[abwstep, below=1.2pt of s2] (s3) {\textit{parent}(c,d) $\Rightarrow$ \textit{older}(c,d)};
\node[abwjoin, below=3.2pt of s3] (j1)
  {\textit{older}(a,b) $\wedge$ \textit{older}(b,c) $\Rightarrow$ \textit{older}(a,c)};
\node[abwjoin, below=1.2pt of j1] (j2)
  {\textit{older}(a,c) $\wedge$ \textit{older}(c,d) $\Rightarrow$ \textit{older}(a,d)};

\begin{scope}[on background layer]
  \node[draw=abwEvidence!55!black, dashed, line width=0.4pt, rounded corners=3pt,
        inner sep=3.5pt, fit=(s1)(s2)(s3)(j1)(j2)] (grp) {};
\end{scope}

\node[abwfact, left=8pt of grp] (factsA)
  {\textit{parent}(a,b)\\\textit{parent}(b,c)\\\textit{parent}(c,d)};
\node[abwgoal, right=8pt of grp] (goalA) {\textit{older}(a,d)};

\draw[abwarr] (factsA.east) -- (grp.west);
\draw[abwarr] (grp.east) -- (goalA.west);

\node[abwpanel, anchor=north west]
  at ($(factsA.west |- grp.south)+(0,-3pt)$) {Direct:};
\node[abwnote, anchor=north east]
  at ($(goalA.east |- grp.south)+(0,-3pt)$) {5 derivation steps};

\node[abwbridge, anchor=north] at ($(grp.south)+(0,-22pt)$) (bridgeB)
  {\textbf{definition:}\ \textit{gp}(x,z) := \textit{parent}(x,y) $\wedge$ \textit{parent}(y,z)\\[1.5pt]
   \textbf{lemma:}\ \textit{gp}(x,z) $\Rightarrow$ \textit{older}(x,z)};

\node[abwfact] (factsB) at (factsA |- bridgeB)
  {\textit{parent}(a,b)\\\textit{parent}(b,c)\\\textit{parent}(c,d)};
\node[abwgoal] (goalB) at (goalA |- bridgeB) {\textit{older}(a,d)};

\draw[abwarr] (factsB.east) -- (bridgeB.west);
\draw[abwarr] (bridgeB.east) -- (goalB.west);

\node[abwpanel, anchor=north west]
  at ($(factsB.west |- bridgeB.south)+(0,-3pt)$) {Bridge-first:};
\node[abwnote, anchor=north east]
  at ($(goalB.east |- bridgeB.south)+(0,-3pt)$) {1 derivation step};

\end{tikzpicture}

%% file: figures/bridge_reference_scores_table.tex
\noindent\begin{minipage}{\linewidth}
\centering
\small
\begin{tabular}{lrr}
\toprule
Family & $S_\varnothing$ & $S^*$ \\
\midrule
Predicate invention & 0.054 & 0.806 \\
Lemma invention & 0.384 & 0.711 \\
Analogy & $0.000^{\dagger}$ & 0.863 \\
Invariant & 0.098 & 0.689 \\
Quotient abstraction & 0.358 & 0.694 \\
Normal form & 0.359 & 0.706 \\
Multi-step & 0.056 & 0.720 \\
\bottomrule
\end{tabular}
\captionof{table}{Empty-candidate ($S_\varnothing$) and gold-bridge ($S^*$) mean scores on 50 public-test worlds per family. These are references, not bounds; $\dagger$ marks the invalid empty analogy candidate.}
\label{tab:bridge_reference_scores}
\end{minipage}\par\medskip

%% file: figures/paired_uncertainty_table.tex
\begin{tabularx}{\textwidth}{@{}X r r r@{}}
\toprule
\textbf{Paired contrast} & \textbf{$n$} & \textbf{$\Delta$ score [95\% CI]} & \textbf{$\Delta$ valid. pp [95\% CI]} \\
\midrule
\multicolumn{4}{@{}l}{\textit{Representation contract (zero shot)}} \\
CT $-$ FD & 350 & +0.186 [0.166, 0.205] & +32.6 [29.4, 35.7] \\
\addlinespace[2pt]
\multicolumn{4}{@{}l}{\textit{Cross-Track paired difficulty shapes}} \\
C1 $-$ C0 & 50 & -0.085 [-0.133, -0.038] & -3.8 [-11.2, +3.6] \\
C2 $-$ C0 & 50 & +0.008 [-0.027, +0.045] & +0.0 [-5.4, +5.4] \\
C3 $-$ C0 & 50 & +0.015 [-0.009, +0.043] & +1.8 [+0.0, +5.4] \\
C4 $-$ C0 & 50 & +0.009 [-0.020, +0.040] & +1.8 [+0.0, +5.4] \\
C5 $-$ C0 & 50 & -0.005 [-0.038, +0.030] & +1.8 [+0.0, +5.4] \\
\bottomrule
\end{tabularx}

%% file: figures/stage2_llama3_3_70b_family_grid.tex
\begin{table*}[t]
\centering
\small
\begingroup
\setlength{\tabcolsep}{3pt}
\renewcommand{\arraystretch}{1.06}
\begin{tabular}{@{}lcccccc@{}}
\toprule
\textbf{Family} & \shortstack{\textbf{FD}\\\textbf{zero}} &
\shortstack{\textbf{FD}\\\textbf{few}} &
\shortstack{\textbf{NLD}\\\textbf{zero}} &
\shortstack{\textbf{NLD}\\\textbf{few}} &
\shortstack{\textbf{CT}\\\textbf{zero}} &
\shortstack{\textbf{CT}\\\textbf{few}} \\
\midrule
Analogy & \textbf{50/50;0.863} & \textbf{50/50;0.863} & 50/50;0.821 & 49/50;0.738 & 50/50;0.687 & 28/50;0.354 \\
Invariant & 2/50;0.021 & \textbf{50/50;0.683} & 8/50;0.073 & 5/50;0.073 & 50/50;0.576 & 50/50;0.641 \\
Lemma invention & 7/50;0.089 & 41/50;0.564 & 32/50;0.405 & 42/50;0.569 & 6/50;0.048 & \textbf{45/50;0.638} \\
Predicate invention & 50/50;0.780 & \textbf{50/50;0.787} & 0/50;0.000 & 48/50;0.775 & 49/50;0.224 & 50/50;0.431 \\
Multi-step theory creation & 0/50;0.000 & 50/50;0.720 & 47/50;0.288 & 31/50;0.402 & 30/50;0.176 & \textbf{50/50;0.722} \\
Normal form & 16/50;0.160 & \textbf{50/50;0.706} & 40/50;0.459 & 41/50;0.535 & 16/50;0.190 & 33/50;0.464 \\
Quotient abstraction & 7/50;0.084 & 49/50;0.680 & 34/50;0.334 & \textbf{50/50;0.689} & 11/50;0.112 & 34/50;0.459 \\
\midrule
\textbf{Overall} & 132/350;0.285 & \textbf{340/350;0.715} & 211/350;0.340 & 266/350;0.540 & 212/350;0.288 & 290/350;0.530 \\
\bottomrule
\end{tabular}
\endgroup
\caption{Completed Stage 2 family grid for Llama 3.3 70B Instruct FP8. Deployment: \path{nvidia/Llama-3.3-70B-Instruct-FP8} via vLLM. Each family contributes 50 public-test worlds per cell. Entries report \emph{valid/50; score}; the overall row reports \emph{valid/350; score}. Bold marks the highest mean score in each row.}
\label{tab:stage2_llama3_3_70b_family_grid}
\end{table*}

%% file: figures/stage2_grok_4_20_family_grid.tex
\begin{table*}[t]
\centering
\small
\begingroup
\setlength{\tabcolsep}{3pt}
\renewcommand{\arraystretch}{1.06}
\begin{tabular}{@{}lcccccc@{}}
\toprule
\textbf{Family} & \shortstack{\textbf{FD}\\\textbf{zero}} &
\shortstack{\textbf{FD}\\\textbf{few}} &
\shortstack{\textbf{NLD}\\\textbf{zero}} &
\shortstack{\textbf{NLD}\\\textbf{few}} &
\shortstack{\textbf{CT}\\\textbf{zero}} &
\shortstack{\textbf{CT}\\\textbf{few}} \\
\midrule
Analogy & \textbf{50/50;0.863} & \textbf{50/50;0.863} & \textbf{50/50;0.863} & \textbf{50/50;0.863} & \textbf{50/50;0.863} & \textbf{50/50;0.863} \\
Invariant & 41/50;0.480 & \textbf{49/50;0.656} & 41/50;0.481 & 50/50;0.567 & 50/50;0.567 & 50/50;0.581 \\
Lemma invention & 49/50;0.675 & 50/50;0.707 & 50/50;0.693 & \textbf{50/50;0.711} & 49/50;0.674 & 47/50;0.667 \\
Predicate invention & 43/50;0.178 & 50/50;0.805 & 50/50;0.803 & 50/50;0.804 & 50/50;0.347 & \textbf{50/50;0.806} \\
Multi-step theory creation & 15/50;0.103 & 49/50;0.706 & 50/50;0.685 & 50/50;0.720 & 50/50;0.540 & \textbf{50/50;0.721} \\
Normal form & 7/50;0.093 & 50/50;0.704 & 47/50;0.540 & 50/50;0.685 & 45/50;0.468 & \textbf{50/50;0.706} \\
Quotient abstraction & 6/50;0.063 & \textbf{50/50;0.694} & 34/50;0.348 & \textbf{50/50;0.694} & 18/50;0.182 & \textbf{50/50;0.694} \\
\midrule
\textbf{Overall} & 211/350;0.351 & \textbf{348/350;0.733} & 322/350;0.630 & 350/350;0.721 & 312/350;0.520 & 347/350;0.720 \\
\bottomrule
\end{tabular}
\endgroup
\caption{Completed Stage 2 family grid for Grok 4.20 Reasoning. Deployment: \path{grok-4.20-0309-reasoning} via the direct xAI API. Each family contributes 50 public-test worlds per cell. Entries report \emph{valid/50; score}; the overall row reports \emph{valid/350; score}. Bold marks the highest mean score in each row.}
\label{tab:stage2_grok_4_20_family_grid}
\end{table*}